\documentclass{article}
\usepackage[T1]{fontenc}
\usepackage{microtype,graphicx,booktabs,array}
\usepackage[hyperfootnotes=false]{hyperref}
\usepackage{xurl}

\usepackage[preprint]{icml2027}
\hypersetup{pdfsubject={Preprint on few-shot retrieval and directional estimation}}
\usepackage{amsmath,amssymb,amsthm,mathtools}
\newtheorem{theorem}{Theorem}[section]
\newtheorem{proposition}[theorem]{Proposition}
\newtheorem{lemma}[theorem]{Lemma}
\newtheorem{corollary}[theorem]{Corollary}
\newcommand{\E}{\mathbb E}
\newcommand{\Prb}{\mathbb P}
\newcommand{\R}{\mathbb R}
\newcommand{\para}[1]{\par\noindent\textbf{#1}\enspace\ignorespaces}
\theoremstyle{remark}

\newcommand{\Var}{\operatorname{Var}}
\newcommand{\ind}{\mathbf 1}
\icmltitlerunning{When Combining Sources Improves Estimation but Hurts Retrieval}
\begin{document}
\twocolumn[
\icmltitle{When Combining Sources Improves Estimation but Hurts Retrieval}
\begin{icmlauthorlist}
\icmlauthor{Anuar Aimoldin}{mbzuai}
\icmlauthor{Ayana Mussabayeva}{mbzuai}
\icmlauthor{Yankai Chen}{mbzuai}
\icmlauthor{Nurdaulet Akhanov}{mbzuai}
\icmlauthor{Xue Liu}{mbzuai}
\end{icmlauthorlist}
\icmlaffiliation{mbzuai}{Mohamed bin Zayed University of Artificial Intelligence (MBZUAI)}
\icmlcorrespondingauthor{Anuar Aimoldin}{\mbox{\href{mailto:anuar.aimoldin@mbzuai.ac.ae}{anuar.aimoldin@mbzuai.ac.ae}}}
\icmlkeywords{few-shot retrieval, score fusion, directional estimation, shrinkage, precision}
\vskip 0.3in
]
\printAffiliationsAndNotice{\raggedright\hyphenpenalty=10000\relax}

\begin{abstract}
\hyphenpenalty=1000
Combining a few relevant examples with an \mbox{independent} source can improve our estimate of what to look for yet leave us with fewer relevant results.
We study few-shot retrieval in a high-dimensional Gaussian model. In the large-pool limit, we show when competition from irrelevant records creates two thresholds in the fraction returned. Below the first, the examples alone maximize precision, while the weight best for estimation helps only above the second. In between, that weight hurts retrieval, yet a smaller one beats both inputs. The precision-optimal source weight never decreases as the list grows.
We observe estimation gains carrying over to image retrieval and trace precision losses to competition in text and EEG retrieval. In EEG-based image retrieval, adding a detector trained on two categories to 16 examples from one improves estimation. All 28 held-out participants show the predicted reversal relative to the examples alone. Mean precision falls 6.8 percentage points in the top five and rises 5.0 in the top fifty. Removing the competing category turns the loss into a gain. Removing as many background images does not.
\end{abstract}

\begin{figure}[!ht]
\centering
\includegraphics[width=\columnwidth]{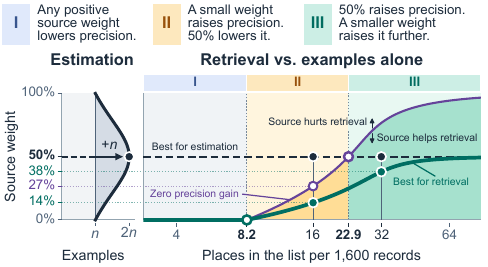}
\caption{\textbf{A smaller source weight helps first.} Each input alone matches $n$ examples in alignment. Their equal mixture matches $2n$. Purple marks ties in precision with the sample. At 16 places, 14\% is best for retrieval, 27\% breaks even and 50\% hurts. At 32, 50\% helps and 38\% is best. The thresholds are population limits.}\label{fig:thresholds}
\end{figure}

\begin{figure*}[t]
\centering
\includegraphics[width=\textwidth]{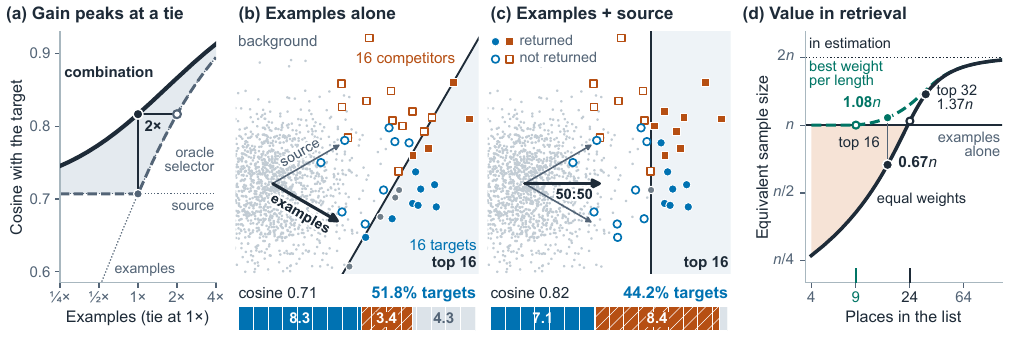}
\caption{\textbf{Equal weights match $2n$ examples in alignment but only $0.67n$ in precision at 16 places.}
(a) The source lies $45^\circ$ from the target. The oracle selects the closer input on each draw. The inputs tie in limiting mean cosine at $1\times$.
(b, c) We rank the same 1,600 records along the bold arrows. Filled markers show the top 16 in a draw chosen to approximate the expected counts (bars). The target extends outside this plane, so the cosine in (c) is $0.82$.
(d) Curves show how many examples alone match expected precision. In this finite pool, gains start at 9 places with the best grid weight at each length (dashed) and 24 with equal weights (solid).}\label{fig:context}
\end{figure*}

\section{Introduction}\label{sec:intro}

When an estimate guides a decision, we can measure the value of additional information in two ways. How much does it improve the estimate, and how much does it improve the decision? In classification, the optimal weights for combining information from several sources can differ depending on whether the goal is to estimate a discriminant direction or to minimize classification error \citep{zhang2026rda}. In retrieval, scores from different sources can be combined \citep{bruch2024fusion} with weights chosen to maximize the gap between the mean scores of relevant and irrelevant records \citep{vogt1999fusion}. Yet users who inspect only a fraction of the collection care about how many relevant records rank above the cutoff \citep{clemencon2007ranking}. We study this tension in few-shot retrieval, where a few relevant examples and an independent source help determine what to look for.

Suppose a research agent seeks studies of the long-term effects of tutoring. It has $n$ relevant papers and an independent summary covering a broader range of tutoring programs. The agent must select $f$ papers from a separate collection for the reader to review. It averages the embeddings of the example papers to obtain one query vector \citep[cf.][]{rocchio1971relevance} and embeds the summary to obtain another. The agent scores each paper by the inner product of its embedding with the query vector. Combining the two queries is therefore equivalent to combining their scores with the same weights. With the summary, the top five could lose a relevant paper to a study of immediate effects, while the top fifty could retain both and gain another relevant one.

We can evaluate the query itself or the ranking it produces. The query estimates the direction that gives relevant records (\emph{targets}) the largest mean score advantage over unrelated ones (the \emph{background}). For estimation, we measure \emph{alignment}, the query's cosine with this direction. For retrieval, we measure \emph{precision}, the fraction of the $f$ available places occupied by targets. A query with better alignment can still retrieve fewer targets.

Some irrelevant records receive systematically higher scores from the additional source than the background does. We call them \emph{competitors}. In the tutoring example, adding the summary can widen the lead of relevant papers over unrelated ones while narrowing it over studies reporting only immediate effects.

Borrowing an idea from transfer learning \citep{hernandez2021scalinglawstransfer}, we put alignment and precision on a common scale. We ask how many examples alone would match the same combination on each measure. In our Gaussian example, the source alone matches $n$ examples in mean alignment. Equal weights then maximize alignment, matching $\boldsymbol{2n}$ examples in the high-dimensional limit (Proposition~\ref{cor:shift}). Can we expect to retrieve as many targets as we would with twice the sample? At 32 places, the combination beats the original $n$ examples but falls short of $2n$. At 16, it loses even to the original sample (Figure~\ref{fig:context}d). When the reader fixes the list length, the agent can still adjust the source weight. A list may be too short to benefit from the weight that maximizes alignment, yet long enough to benefit from the source. We study when these two decisions come apart.~\textbf{Our~contributions.}

\para{(i) From estimation to retrieval.}
We establish when a mixture and a larger sample that match in alignment also match in retrieval precision. In our high-dimensional Gaussian model, this equivalence holds in a fixed pool with a homogeneous background. Even one competitor favored by the source breaks it at every list length short of the full pool (Proposition~\ref{prop:rival}). In our example, the mixture matches $\boldsymbol{0.67n}$ examples at 16 places and $\boldsymbol{1.37n}$ at 32.

\para{(ii) Two retrieval thresholds.}
When increasing the source weight from zero initially raises competitors' mean scores faster than targets', we derive two distinct thresholds for the fraction returned in the large-pool limit (Theorem~\ref{thm:two}). Above the first, some mixture beats both inputs. The best-aligned mixture does so only above the second. The precision-optimal weight never decreases with list length and remains below the alignment-optimal weight (about 14\% versus 50\% at 16 places in Figure~\ref{fig:thresholds}).

\para{(iii) Empirical evidence.}
Across four image datasets, combining CLIP queries of similar alignment roughly doubles the effective sample size for retrieval. We find an empirical counterpart to the two thresholds in EEG-based image retrieval, where a smaller source weight begins to improve precision 20 places earlier than the weight chosen for estimation. In both EEG and biographical search, removing competitors reduces or reverses precision losses that persist after removing equally many unrelated records.

\section{The Gain from Combining for Estimation}\label{sec:setup}

\subsection{Two Inputs and a Common Target}

Center the records on the background mean. Let $\theta=\Delta u_\star$ be the population mean of relevant records, with unknown length $\Delta>0$ and unknown unit direction $u_\star$. A unit query $v$ gives targets a mean score of $v^\top\theta=\Delta v^\top u_\star$. Its \emph{alignment} $v^\top u_\star$ is the fraction of the largest possible mean lead over background that the query achieves.

In $d$ dimensions we observe $n$ independent examples $x_i\sim\mathcal N(\theta,I_d)$ and a unit direction $u$ from an independent source. We condition on $u$ and write $c=u^\top u_\star$ for its unknown signed alignment. A summary generated from the sample itself could share its noise and violate this independence.

Let $\bar x$ be the sample mean. Write $X=\sqrt n\,\bar x$, $\kappa=n\Delta^2$ and $x=\kappa/d$. Then
\[
 X=\sqrt\kappa\,u_\star+Z,\qquad Z\sim\mathcal N(0,I_d).
\]
The sample gives the query $Q=X/\|X\|$. The ratio $x=\kappa/d$ compares signal energy with expected noise energy. As $d$ grows at fixed $x>0$, the noise energy concentrates around $d$ and the alignment of $Q$ concentrates around
\[
 q(x)=\sqrt{x/(1+x)}.
\]

\para{How far should the query turn?}
Decompose $X=Tu+X_\perp$, where $T=u^\top X$ and $r=\|X_\perp\|$. The projection $T$ carries one coordinate of noise. The residual carries $d-1$. Keep the projection and shrink the residual. For $d\ge4$ and $(z)_+=\max(z,0)$, set
\begin{equation}
 \widehat b=Tu+\big(1-(d-3)/r^2\big)_+X_\perp,\quad
 R=\widehat b/\|\widehat b\|.
 \label{eq:shrink}
\end{equation}
A zero residual contributes zero. This is positive-part James--Stein shrinkage in $d-1$ dimensions \citep{james1961estimation,lindley1972bayes}. Writing $\eta$ for the multiplier of $X_\perp$ gives $\widehat b=\eta X+(1-\eta)Tu$. The weights $1-\lambda$ on $Q$ and $\lambda$ on $\operatorname{sign}(T)u$ are proportional to $\eta\|X\|$ and $(1-\eta)|T|$.

\subsection{How Many Examples Does the Source Add?}\label{sec:tie}

Consider two oracles that know $u_\star$. The \emph{oracle selector} chooses the closest of $Q,u,-u$ on each draw. The \emph{plane oracle} can choose any unit vector in $S=\operatorname{span}(u,X)$. Let $\Pi_S$ denote orthogonal projection onto $S$. The plane oracle normalizes $\Pi_S u_\star$. Their mean alignments are
\[
 A_{\rm pick}=\E\max\{Q^\top u_\star,|c|\},\qquad
 A_{\rm plane}=\E\|\Pi_S u_\star\|.
\]
The gap $A_{\rm plane}-A_{\rm pick}$ measures the cost of discarding an input even when the choice is always correct. How much of this gap can we close without knowing the target? The plane oracle points along $\Pi_S\theta$. We estimate this projection by $\widehat\theta_S=\widehat b/\sqrt n$. Even though the sample determines $S$, we~have
\begin{equation}
 \E\|\widehat\theta_S-\Pi_S\theta\|^2\le 3/n .
 \label{eq:planerisk}
\end{equation}
This bounds the expected squared error in the mean target score uniformly over all unit queries in the plane. Normalization turns this estimate into a guarantee on alignment (Appendix~\ref{app:use}).

Let $A_Q(n)$ and $A_R(n)$ be the expected alignments of the sample and the combination. Define the equivalent sample size $N_A$ by $A_Q(N_A)=A_R(n)$, varying the sample size continuously through $\kappa$. To interpret the answer, first find how many examples match the correctly oriented source alone. Solving $q(x)=|c|$ gives the sample size at the tie to leading order
\[
 s=\frac{c^2}{1-c^2},\qquad n_\star=\frac{ds}{\Delta^2}.
\]

\begin{samepage}\begin{proposition}[Combining versus choosing]\label{cor:shift}
Fix $0<|c|<1$ and $\Delta>0$. Let $d$ grow with $x=n\Delta^2/d$ in a compact subinterval of $(0,\infty)$. Then
the combination matches
\[
 N_A=n+n_\star+O(1)
\]
examples alone in mean alignment.
If $x\to x_0>0$, the gain $A_R(n)-A_{\rm pick}$ tends to
\[
 q(x_0+s)-\max\{q(x_0),|c|\}.
\]
This limit is positive for every $x_0>0$ and peaks at $x_0=s$, where $N_A/n\to 2$.
\end{proposition}\end{samepage}

\para{Why the sample sizes add.}
The same limiting geometry arises in eigenvector shrinkage \citep[Sec.~3.2]{seong2026augmented}. In our model, the source and the sample residual contribute the two terms in the limiting squared alignment,
\[
 c^2+\frac{x(1-c^2)^2}{1+x(1-c^2)}=q(x+s)^2.
\]
Since $x=n\Delta^2/d$, adding $s$ to $x$ is equivalent to adding $n_\star$ examples, regardless of $n$.
Without knowing $c$ or $\kappa$, the rule comes within $O(d^{-1})$ of the plane oracle in mean alignment. The error in approximating $A_R(n)$ by $q(x+s)$ is of the same order as the change from one more example, giving the bounded remainder in $N_A$ (Appendix~\ref{app:shift}).

Before the tie, the selector's limiting alignment stays at $|c|$ while the combination improves. After the tie the selector follows the sample, which gains faster as $q$ flattens out. At the tie, $Q$ and the oriented source have equal limiting alignment, so equal weights are optimal. At $45^\circ$ this raises the cosine from 0.707 to 0.816 (Figure~\ref{fig:context}a).

\begin{figure*}[t]
\centering
\includegraphics[width=\textwidth]{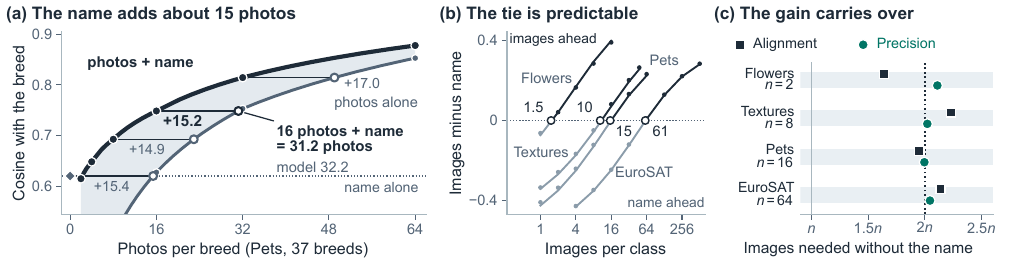}
\caption{\textbf{Near the predicted tie in alignment, a class name roughly doubles the effective sample size for retrieval.}
(a) Horizontal segments show how many extra photos replace the name at equal mean cosine.
(b) Lines and dots show predicted and observed differences in mean cosine (images alone minus name alone). Open circles mark observed ties interpolated in $\log_2 n$.
(c) We use the tested $n$ nearest each predicted tie in (b). Each marker shows how many images alone match $n$ images plus the name in alignment or precision.}\label{fig:overview}
\end{figure*}

\subsection{How Many Photos Is a Breed Name Worth?}\label{sec:replay}

Mixing image and text prototypes can improve estimates of class means in few-shot classification \citep{goswami2026project,li2026blending}. How many photos match a breed name in mean alignment? Proposition~\ref{cor:shift} predicts that the name should add roughly that many photos to a sample. Oxford-IIIT Pets \citep{Parkhi_2012} contains photos of 37 cat and dog breeds. For each breed, we use frozen CLIP \citep{pmlr-v139-radford21a} to embed a few photos and the breed name in a common space. We predicted alignment curves before sampling, using separate labeled images to estimate target directions, signal and noise. Our variant of~\eqref{eq:shrink} estimates noise and background, then maximizes estimated alignment over a grid of source weights. It uses only the sample photos, the prompted name and unlabeled background statistics (Appendices~\ref{app:rw} and~\ref{app:clipalign}).

Across the four datasets in Figure~\ref{fig:overview}b, the model predicts the tie within about $5\%$ and combining beats the oracle selector near the predicted tie (Table~\ref{tab:clip}). On Pets, we predict a tie at 15.9 photos and observe it at 15.4. Predicted and observed gains over the selector peak at 16 photos. At this size the mean gain over draws is positive for each of the 37 breeds.

Across five sample sizes from 2 to 32, the name adds the equivalent of 13 to 17 photos (Figure~\ref{fig:overview}a). With 16 photos, the mixture matches \textbf{31.2~photos} alone, close to the predicted 32.2. The name thus adds 15.2 photos, almost exactly the 15.4 it is worth on its own.

\section{From Alignment to Retrieval Precision}\label{sec:budget}

Does this gain carry over to retrieval? For CLIP we set $f=h$, the number of targets in a separate pool. On Pets, 16 photos and the name match \textbf{31.9 photos} alone. Near the predicted ties on all four datasets, $n$ images and the class name match $1.99n$ to $2.11n$ images alone in mean precision (Figure~\ref{fig:overview}c, Appendix~\ref{app:cliplists}). When does this correspondence break down?

\subsection{Holding Alignment Fixed}\label{sec:pool}

In our Gaussian model, two unit queries with the same alignment give targets the same score distribution. They can still differ in how highly they score competitors.
A query $v$ ranks $M$ fresh records by inner product. Exactly $h$ are targets. The labels are hidden. For $1\le h,f<M$, let $P_Q(n,f)$ and $P_R(n,f)$ denote expected precision in the top $f$ for the sample and combined queries. For a fixed pool design, the equivalent sample sizes solve
\begin{equation}
\begin{aligned}
 A_Q(N_A)&=A_R(n) &&\text{for alignment},\\
 P_Q(N_P,f)&=P_R(n,f) &&\text{for precision}.
 \end{aligned}
 \label{eq:equiv}
\end{equation}
We invert the sample curve where it increases and a match exists. If $N_P<n$, the mixture loses to the sample.

\para{When alignment suffices.}
Choose the query before drawing the pool. Conditional on labels, draw the records independently, targets from $\mathcal N(\theta,I_d)$ and background from $\mathcal N(0,I_d)$. Scores have unit variance. Raising the target mean $a=\Delta v^\top u_\star$ strictly increases expected precision at every list length (Lemma~\ref{lem:transfer}(i)).
This dependence is nonlinear, so comparing mean alignments alone need not order the lists. In the regime of Proposition~\ref{cor:shift}, however, the cosines concentrate. At the tie, $R$ beats the selector and comes within $O(d^{-1})$ of the plane oracle in expected precision for fixed $M,h,f$ (Lemma~\ref{lem:transfer}(ii)).

\para{Adding competitors.}
Choose $B>0$ and orient the source so that $0<c<1$. Replace $g$ background records with competitors drawn independently from $\mathcal N(Bu,I_d)$. Their mean score $b=Bv^\top u$ depends on the query's alignment with the source. If we replace the source with $n_\star$ extra examples, do we preserve precision as well as alignment?

\begin{proposition}[Equal alignment, different precision]\label{prop:rival}
Under the assumptions of Proposition~\ref{cor:shift}, let $x\to x_0>0$ with $0<c<1$. Fix $M,h$, $B>0$ and $0\le g\le M-h$. The mixture $R$ uses $n$ examples and the source, while $Q$ uses $n+n_\star$ examples alone. The two queries have the same limiting alignment. For any $1\le f<M$, they also have equal limiting expected precision if $g=0$. Even one competitor ($g\ge1$) gives $Q$ a strict advantage at every such list length.
\end{proposition}

Both queries give targets the same limiting mean score $\Delta A$, with $A=q(x_0+s)$. Shrinkage preserves the projection onto $u$, so after normalization $R$ points closer to $u$. The mean competitor score rises from $BcA$ for the larger sample to $Bc/A$ for the mixture (Appendix~\ref{app:rival}).
In Figure~\ref{fig:context}, keep the query fixed in a pool of 1,600 records with 16 targets. At 16 places, replacing eight background records by competitors reduces $N_P$ from $2n$ to $1.14n$. Replacing eight more reduces it to $0.67n$ (Table~\ref{tab:equiv}).

\para{Could a better estimate avoid this loss?}
The plane oracle knows the target and maximizes alignment within $S$. Yet it incurs the same limiting loss as $R$. For fixed $M$, their expected precisions differ by $O(d^{-1/2})$ at every $f<M$ (Corollary~\ref{cor:direct}).

\subsection{Two Thresholds for the Length of the List}\label{sec:twobudgets}

At 16 places with eight competitors, the mixture loses to the $2n$ examples it matches in alignment but beats the $n$ examples we have. With sixteen competitors, it loses even to the original sample.

In Figure~\ref{fig:context}b--c, moving from the sample to equal weights raises the targets' mean lead over background from $2.83$ to $3.27$ standard deviations. Their lead over competitors falls from $+0.83$ to $-0.20$. Which change matters more depends on who competes for the last place. With the inputs and pool composition fixed, how long must the list be for some mixture to beat the sample? How long for the best-aligned mixture?

We now vary the source weight $\lambda\in[0,1]$ in $(1-\lambda)Q+\lambda u$. Normalizing the mixture preserves its ranking. As $\lambda$ increases, the unit query $v$ moves along an arc from $Q$ to $u$. Its projection $t=v^\top u$ increases and determines the mean competitor score $Bt$. With $e=X_\perp/\|X_\perp\|$,
\[
 v(t)=tu+\sqrt{1-t^2}\,e.
\]
As $d\to\infty$ with $\kappa/d\to x_0>0$, the projection at zero source weight tends to $t_Q>0$ and the alignment of $e$ tends to $\xi$, where
\[
 t_Q=cq(x_0),\quad
 \xi=\frac{\sqrt{x_0}(1-c^2)}{\sqrt{1+x_0(1-c^2)}}.
\]
The limiting mean scores of targets and competitors are
\begin{equation}
 a(t)=\Delta\big(ct+\xi\sqrt{1-t^2}\big),\qquad b(t)=Bt.
 \label{eq:arc}
\end{equation}
The background mean score is zero. The projection of $R$ from~\eqref{eq:shrink} tends to the maximizer of $a$, at $t_R=c/\sqrt{c^2+\xi^2}$. Thus $t_Q<t_R<1$.

\para{The tradeoff.}
Suppose the mean competitor score initially rises faster than the mean target score as we add weight to the source, $B>a'(t_Q)$. From $t_Q$ to $t_R$, targets pull ahead of the background. Their lead over competitors, $m(t)=a(t)-Bt$, shrinks throughout because $a'$ decreases. Beyond $t_R$ both margins shrink. Where should we stop?

To compare list lengths across pool sizes, we let the pool grow with the fraction returned $f/M$ tending to $\alpha\in(0,1)$. We keep the limiting score distributions fixed and let the proportions of targets, competitors and background tend to positive $\pi_T,\pi_C,\pi_0$, respectively. Write $P_\alpha(t)$ for limiting precision.

\para{Two meanings of a useful source.}
Relative to the sample alone, the gains in precision from optimizing over the arc and from using the best-aligned query $t_R$ are
\[
\begin{aligned}
 G_{\rm opt}(\alpha)&=\max_{t_Q\le t\le1}P_\alpha(t)-P_\alpha(t_Q),\\
 G_R(\alpha)&=P_\alpha(t_R)-P_\alpha(t_Q).
\end{aligned}
\]
The option to use the source has nonnegative value. Committing to the best aligned query can have a cost.
If $B\le a'(t_Q)$, a small positive weight improves precision at every interior fraction (Appendix~\ref{app:twoproof}). When competitors gain faster, the two gains turn positive at different list lengths.

\begin{theorem}[Two thresholds]\label{thm:two}
For the scores in~\eqref{eq:arc} on $t\in[t_Q,1]$ with $B>a'(t_Q)$, there are thresholds $0<\alpha_{\rm use}<\alpha_{\rm JS}<1$ for the fraction of records returned.\newline
\textup{(i)} Below $\alpha_{\rm use}$, the sample alone uniquely maximizes precision. At the threshold it remains optimal. Above it, a mixture with $t\in(t_Q,t_R)$ strictly beats both inputs.\newline
\textup{(ii)} The James--Stein rule $R$, with limiting projection $t_R$, loses to the sample below $\alpha_{\rm JS}$, ties it there and beats both inputs above it.\newline
\textup{(iii)} As the fraction returned grows, the optimal projection cannot decrease. Above $\alpha_{\rm use}$ all optima lie strictly between $t_Q$ and $t_R$ and approach $t_R$ as $\alpha$ tends to one.
\end{theorem}

Figure~\ref{fig:thresholds} shows three regimes. In~I, no mixture beats the sample ($G_{\rm opt}=0>G_R$). In~II, $R$ loses to the sample but a smaller weight beats both inputs \mbox{($G_{\rm opt}>0>G_R$)}. In~III, $R$ beats both inputs but \textbf{still gives the source too much weight} ($G_{\rm opt}>G_R>0$).

\para{Why the order changes only once.}
Fix \emph{recall}, the fraction of all targets we wish to recover. Let $\Phi$ be the standard normal distribution function and $\bar\Phi=1-\Phi$. A cutoff $a(t)+z$ recovers a fraction $\bar\Phi(z)$ of the targets. The required fraction of the pool is
\begin{align}
 F(t,z)&=\pi_T\bar\Phi(z)+\pi_0\bar\Phi(z+a(t))\notag\\
 &\quad+\pi_C\bar\Phi(z+m(t)).
 \label{eq:poolmass}
\end{align}
When $F(t,z)=\alpha$, precision is $P_\alpha(t)=\pi_T\bar\Phi(z)/\alpha$. At equal recall, moving from $t_Q$ toward $t_R$ admits more competitors but fewer background records. For any two such queries the ratio of background places saved to competitor places lost grows strictly from zero to infinity with recall (Lemma~\ref{thm:critical}). The query needing fewer places at a given recall achieves higher recall, hence higher precision, at the other's list length. Their precision curves thus cross exactly once, ruling out a switch back to a smaller optimal weight.

\para{Why does a smaller weight help first?}
At the second threshold, the best aligned combination just matches the precision of the examples alone. A slight reduction in source weight barely changes the mean target score, already at its maximum, but immediately lowers the mean competitor score. Indeed, $a'(t_R)=0$ while $b'(t_R)=B>0$. At the same recall the lighter mixture needs fewer places. It therefore wins at the tie and still wins on slightly shorter lists.

In the large-pool limit, the optimal weight can jump from zero at the first threshold (Appendix~\ref{app:twoproof}). Just above such a jump, a small weight can hurt even when a larger one helps. To see the risk of testing only a small weight in a finite pool, raise $B$ from 4 to 9 in Figure~\ref{fig:context}. At 23 places, expected precision is $28.05\%$ for the sample, $27.51\%$ at weight $0.10$ and $28.46\%$ at weight $0.50$.

\para{Who takes the last place?}
At an interior optimum, differentiating~\eqref{eq:poolmass} shows that $a'(t)/B$ equals the share of competitors among non-targets at the cutoff, measured by their densities there. Even a rare group can dominate near the last place. Since $a'$ decreases, a higher share there means less weight on the source.

\subsection{Choosing a Weight Without Pool Labels}\label{sec:unlabeled}

We observe the cutoff $s_f(v)$, the last score returned by each unit query $v$ on the arc, without labels. In Section~\ref{sec:setup}, better alignment meant a higher mean target score. Here its lead over the cutoff matters. Precision is $h/f$ times recall. We approximate recall by the probability $\Phi(v^\top\theta-s_f(v))$ that a fresh target clears the cutoff. With the background mean known, we reuse $\widehat\theta_S$ from Section~\ref{sec:tie} and maximize
\[
 \underbrace{\qquad v^\top\widehat\theta_S\qquad}_{\text{estimated mean target score}}
 -
 \underbrace{\quad s_f(v)\quad}_{\text{observed cutoff}}.
\]
Subtracting the observed cutoff leaves the estimation error unchanged, so~\eqref{eq:planerisk} applies simultaneously to all mixtures. As the source gains weight, competitors can raise the cutoff faster than the target mean rises. The rule captures this effect without identifying them.

For $h$ independent Gaussian targets and arbitrary non-targets, the expected precision loss relative to the best mixture chosen with pool labels is $O((h/f)(n^{-1/2}+h^{-1/2}))$ (Proposition~\ref{prop:observed}). This bound is independent of $d$ but can exceed one for short lists. In the three-group model at a fixed fraction returned, the rule attains optimal limiting precision on the arc (Corollary~\ref{cor:consistent}, Appendix~\ref{app:budgetrule}).

\subsection{The Two Decisions in a Finite Pool}\label{sec:lists}

\para{When does a mixture beat the sample?}
With the limiting directions of Section~\ref{sec:twobudgets} and at least one competitor, slightly reducing the alignment-optimal weight improves expected precision for every $f<M$ (Appendix~\ref{app:rival}). In Figure~\ref{fig:context} ($B=4$), Regime II begins at \textbf{9 places}, when a mixture first beats the sample. Regime III begins at \textbf{24}, when equal weights first do so (Proposition~\ref{prop:integer}). The population thresholds in Figure~\ref{fig:thresholds} are 8.16 and 22.93 places per 1,600 records (Appendix~\ref{app:twoproof}).

\para{Can a fixed weight beat a list oracle?}
On each draw, the \emph{list oracle} sees the labels and takes the input list with more targets \citep{lillis2020evaluation}. Its advantage over the better input vanishes in the limit of Theorem~\ref{thm:two} as both precisions concentrate.
At 16 places, fixing the source weight at about $14\%$ before the draw yields $\mathbf{53.02\%}$ expected precision. The sample achieves $51.78\%$, equal weights $44.25\%$ and the oracle at most $52.46\%$ (Table~\ref{tab:certified}). At 32 places even equal weights beat the oracle.

\begin{table}[t]
\centering
\caption{\textbf{Three list lengths, three choices of weight.} EEG retrieval with a detector trained on two categories and 16 examples from one. We report estimated alignment and mean precision (\%) for 28 held-out participants. Shrinkage sets the detector weight per query. The pilot model sets one per list length. Bold entries mark mixtures that beat both inputs in that column. The oracle uses labels to choose the better input list on each draw.}\label{tab:eeg}
\small
\setlength{\tabcolsep}{3pt}
\begin{tabular*}{\columnwidth}{@{\extracolsep{\fill}}lrrrr@{}}
\toprule
Method & Alignment$\uparrow$ & Top 5$\uparrow$ & Top 20$\uparrow$ & Top 50$\uparrow$\\
\midrule
Sample & .803 & 59.3 & 53.3 & 41.7\\
Detector & .943 & 49.7 & 49.5 & 46.3\\
Shrinkage & \textbf{.949} & 52.5 & 51.3 & \textbf{46.7}\\
Pilot model & varies & 59.3 & \textbf{54.2} & \textbf{46.8}\\
\multicolumn{2}{@{}l}{\emph{Detector weight (pilot)}} & $0$ & $0.25$ & $0.80$\\
\midrule
List oracle & varies & 65.2 & 56.2 & 46.7\\
\bottomrule
\end{tabular*}
\end{table}

Near the predicted CLIP ties, the mixture chosen for alignment (Section~\ref{sec:replay}) beats both inputs in mean precision on all four datasets. It beats the list oracle on textures and satellite scenes and trails it on flowers. On Pets the interval for the gain includes zero (Table~\ref{tab:cliplists}).
The CLIP experiment uses one list length per class. To see how the gain changes as we read further down the same ranking, we turn to EEG.

\begin{figure*}[t]
\centering
\includegraphics[width=\textwidth]{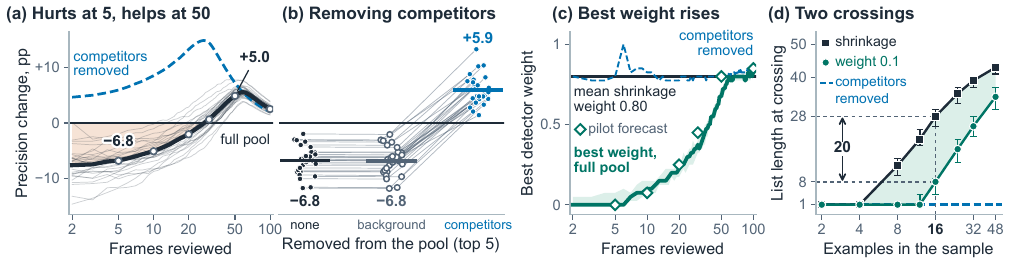}
\caption{\textbf{Removing competitors turns a top-five loss into a gain for all 28 participants.} Panels (a)--(c) use 16 EEG examples.
(a, b) Precision of shrinkage minus that of the examples alone, in percentage points. Thin lines track participants and thick lines show means. Open circles show the control that removes as many random background frames as there are competitors.
(c) Weights maximizing mean precision on the evaluation data. Diamonds show pilot forecasts for the full pool.
(d) Each crossing marks the first list length from which a rule beats the sample in mean precision through 100 places. The arrow shows the gap at $n=16$. Without competitors, both rules help from the first place (blue dashed line). The band in (c) and bars in (d) show pointwise $95\%$ bootstrap intervals over participants.}\label{fig:eeg}
\end{figure*}

\section{Retrieving One of Two Categories in EEG}\label{sec:eeg}

In one NeuBCI task \citep{Li_2025}, researchers recorded electroencephalographic (EEG) responses as participants viewed ten satellite images per second, looking for both harbors and parking lots. Suppose an analyst wants to use these responses to retrieve only harbor images. The sample consists of EEG responses to $n$ labeled harbor images. The additional source is a detector trained to distinguish both rare categories from the background. Parking lots are therefore competitors. A typical pool of 1,000 images contains about 30 targets and 30 competitors.

For any given query, we can vary the list length while keeping both inputs and all image scores fixed. Should the analyst give the detector the same weight when reviewing five images as when reviewing fifty?

Shrinkage with estimated noise (Appendix~\ref{app:eegsetup}) gives the detector one weight per query, regardless of list length. We fit a score model using labels from 15 pilot participants. Unlike the model in Theorem~\ref{thm:two}, it allows unequal score variances and a competitor mean off the detector axis. For each sample size and list length, the pilot model chooses the weight predicted to retrieve the most targets. We fixed the primary comparisons and pilot weights before evaluating the 28 held-out participants (Table~\ref{tab:eegdesign}). Neither rule uses their pool labels to set weights. For each participant we average over three tasks and both target choices per task.

\subsection{Three Decisions with the Same 16 Examples}

On a separate block, we estimate alignment from the targets' normalized mean lead over background. With 16 examples, shrinkage gives the detector weight $0.80$ on average and raises alignment from $0.803$ to $0.949$ (Table~\ref{tab:eeg}, Appendix~\ref{app:eegmeas}). How much carries over to retrieval?

At five places, shrinkage lowers mean precision by 6.8 percentage points relative to the examples alone $[5.9,7.7]$. Extending the same ranking to fifty places turns this loss into a gain of 5.0 points $[4.5,5.4]$. The reversal holds for \textbf{all 28 participants} (Figure~\ref{fig:eeg}a). At fifty places, shrinkage also beats the detector alone by 0.39 points $[0.30,0.47]$. Brackets give paired $95\%$ bootstrap intervals.
The pilot model ignores the detector at five places. At fifty it gives the detector a weight of $0.80$, matching the mean shrinkage weight.

\para{Can the detector help before shrinkage does?}
With 16 examples and 20 places, the pilot mixture (weight $0.25$) beats both inputs, gaining 0.9 points $[0.6,1.3]$ over the sample. Shrinkage loses 2.0 points $[1.2,2.7]$, giving the pattern of Regime II (Table~\ref{tab:eeg}). At the same list length with 24 examples, shrinkage loses 3.1 points, while the pilot gain falls to 0.1 points with an interval including zero (Appendix~\ref{app:eegmodel}).

\subsection{Removing the Competing Category}

Why does shrinkage hurt at five places? The detector favors both harbors and parking lots over background images. If parking lots displace harbors, removing them should reverse the loss. At fixed scores, removing competitors turns the 6.8-point loss into a \textbf{5.9-point gain} $[5.0,6.9]$. Removing as many random background frames leaves a 6.8-point loss. Both signs hold for all 28 participants (Figure~\ref{fig:eeg}a--b).

At five places, removing competitors raises the detector weight that maximizes mean precision on the evaluation data from zero to $0.80$. At 100 places, it stays at $0.825$. Removing as many background frames leaves both original weights unchanged (Figure~\ref{fig:eeg}c, Appendix~\ref{app:eegmeas}).

\para{How much earlier can a smaller weight help?}
With 16 examples, a fixed weight of $0.1$ beats both inputs in mean precision at every length from 8 to 27, while shrinkage loses to the sample. Both beat the sample from 28 through 100. Their crossings are \textbf{20 places} apart $[18,22]$. Weight $0.1$ helps earlier for all tested $n\ge8$ (Figure~\ref{fig:eeg}d).

Fixed weights tuned for alignment on the pilot reproduce all eight shrinkage crossings (Appendix~\ref{app:eegmeas}). Without competitors, all three rules beat the sample from 1 to 100 places at every sample size, closing the gap. Removing as many random background frames changes the original gap by at most one place.

\para{What is the detector worth?}
On Pets, 16 photos and a breed name matched 31.2 photos alone in alignment and 31.9 in precision at the chosen list length. In EEG, we vary only the list length. By retrospective interpolation, shrinkage with 16 examples matches \textbf{6.7 examples} alone at five places and \textbf{29.2} at forty. At fifty, shrinkage beats 32 examples alone by 1.40 points $[1.13,1.66]$ (Appendix~\ref{app:eegmeas}).

\subsection{What Does Ignoring List Length Cost?}

At each $(n,f)$ we average precision losses across participants. For each participant the reference weight is tuned on the other 27 (Table~\ref{tab:eegloss}).

Without pilot labels, shrinkage loses up to 7.09 percentage points across 48 settings and the cutoff rule (Section~\ref{sec:unlabeled}) up to 4.06. On the pilot we choose one weight per sample size to minimize the worst loss across six list lengths.

On new participants, the worst loss falls from \textbf{2.18 points} with one weight to \textbf{0.37} with direct pilot tuning per length and \textbf{0.34} with the pilot score model. Direct tuning helps at all eight sample sizes. At the three largest sizes, the model predicts the shrinkage crossing seven to eight places early (Table~\ref{tab:eegthresholds}). Even between the predicted and observed crossings, it loses at most 0.26 points.

\section{Related Work}\label{sec:scope}

\para{Combining estimates.}
Mixing two predictors can attain optimal rates against the best predictor in a dictionary even when selectors cannot \citep{tsybakov2003optimal,gaiffas2011hyper}. We isolate the cost of discarding an input by giving the selector the true target direction and letting it choose anew on each draw.

\looseness=-1 We use classical shrinkage toward a subspace \citep{stein1956inadmissibility,james1961estimation,lindley1962discussion}. For leading eigenvectors, shrinking toward reference directions \citep{goldberg2023james} can recover an oracle projection asymptotically \citep{gurdogan2022multiple}. Our limiting squared alignment matches the single-spike formula of \citet{seong2026augmented}. For a Gaussian mean, we control the expected cosine to order $1/d$.\ \citet{aimoldin2026source} use the same rule and projection error identity to bound minimax regret against a learner given the signal strength and source angle. Our plane oracle knows the target direction itself.

{\clubpenalty=10000
\para{Measuring the value of a source.}
Transfer learning studies how the relation between source and target affects sample requirements \citep{hanneke2019value,li2022transfer,reeve2021adaptive}. \citet{hernandez2021scalinglawstransfer} measure how much data a model trained from scratch needs to match a pretrained model's loss. We match alignment and precision separately. For a fixed mixture, the retrieval gain in examples can change sign with list length.\par}

\para{Estimation and ranking.}
Adding the same vector to every class prototype can increase estimation error yet leave the winning class unchanged under inner-product scoring \citep{li2026blending}. In retrieval, shifting a query can improve alignment while moving a target down the list.
\citet{weller-etal-2024-generative} find that generative expansion can push relevant documents out of the top ten even for strong retrievers. The cutoff can also guide the choice of weights. \citet{meisner2021combining} combine biomarkers to maximize sensitivity at a fixed false positive rate. \citet[Eq.~10]{mackey2018quantiles} compare labeled positives with a quantile of all scores. We ask how the preferred weights change as the fraction returned grows, holding score distributions fixed. Under the conditions of Theorem~\ref{thm:two}, the limiting precision curves of any two distinct weights from zero to the alignment optimum cross exactly once.

\section{Discussion}\label{sec:discussion}

Two queries can give targets the same mean score yet differ in how strongly they favor competitors. A weight chosen to maximize the targets' mean lead over background can overlook a small group that dominates the top of the ranking. Our results identify when this group changes the optimal weight and how its influence recedes as the list grows.

\para{Diagnosing competition.}
In RWKU we seek Wikipedia sentences about one person. Generated biographies supply the source. We compare a weight chosen for alignment with one tuned for precision on other people. With two examples, we replace half the LLaMA3 biographies with those of a random competitor. Sentences about the competitor take 4.51 of 16 places under the alignment rule versus 1.00 under the tuned weight. Across five sample sizes and four replacement levels, removing these sentences from the pool at fixed weights cuts the alignment rule's deficit from 2.53 to 0.61 points. Removing as many random unrelated sentences leaves it at 2.54 (Appendix~\ref{app:rwkuquality}).

{\clubpenalty=10000
\para{Source quality and representation.}
Even for estimation alone, the number of examples a source is worth depends on its content and representation. With MiniLM, 48 archived posts match 24.5 recent posts by the same writer in mean alignment. Replacing half the archive with other writers' posts reduces the match to 6.4 (Appendix~\ref{app:blogtie}). On Jigsaw we target insults. A source mixing equal numbers of other toxic comments and clean comments about music matches 3.4 examples with MiniLM and 9.4 with Qwen. With parameters measured separately in each representation, the model predicts 3.3 and 9.4. In all 23 comparisons with both predicted ties in range, the model captures the direction of the shift (Figure~\ref{fig:textties}b).\par}

\para{Scope.}
A single ranking by posterior relevance probability maximizes expected precision at every list length \citep{robertson1977probability,clemencon2007ranking}. With competitors, a convex mixture of two query vectors need not reproduce this ranking (Appendix~\ref{app:odds}). We establish the two thresholds for such mixtures under the conditions of Theorem~\ref{thm:two}, with Gaussian scores of equal variance, positive limiting group proportions and competitors centered along the source direction. At a fixed fraction returned, both thresholds also hold for binary NDCG in the large-pool limit (Appendix~\ref{app:twoproof}). The comparison at equal alignment extends to binary NDCG and ROC AUC (Appendix~\ref{app:rival}).

When the review budget is fixed, reducing the source weight can turn a loss into a gain without requiring the reader to inspect another record. Below the first threshold, however, no positive weight helps. A longer list can make the source useful well before it is worth giving it the weight that best estimates the target.

\clearpage
\section*{Impact Statement}
An additional source can improve a query's alignment with the target while pushing relevant records beyond the review cutoff. Analysts who rely on the retrieved records alone may therefore form a distorted view of the available evidence. Our results distinguish when reducing the source weight can improve retrieval within the existing review budget and when benefiting from the source requires reviewing more records. Auditing omitted records can help reveal such distortions. Access to EEG recordings should be restricted to protect participant privacy.

\section*{AI Disclosure Statement}
We used GPT-6.3 Astra and Claude Opus 5.5 to assist with literature searches, figure preparation, and manuscript revision under close author supervision. We also used them to sketch initial proofs of the corollaries, which the authors then checked, corrected, and completed, and to double-check the theory. The models provided coding support for experiments we designed, following our step-by-step implementation instructions, evaluation protocols, and reproducibility requirements. The authors verified all AI-assisted content and take full responsibility for the manuscript.

\begingroup
\urlstyle{same}
\newcommand{\doi}[1]{doi: \href{https://doi.org/#1}{\nolinkurl{#1}}}

\endgroup
\clearpage
\appendix

\onecolumn
\makeatletter\setlength{\@fptop}{0pt}\setlength{\@fpsep}{12pt}\setlength{\@fpbot}{0pt plus 1fil}\makeatother

\section*{Map of the Appendix}

Appendices~\ref{app:use}--\ref{app:equiv} prove the three main results in order. Appendix~\ref{app:plane} fixes the pool size as the dimension grows. Appendix~\ref{app:equiv} then lets the pool grow at a fixed fraction returned and checks the thresholds in the finite example.

\begin{center}
\small
\renewcommand{\arraystretch}{1.12}
\begin{tabular}{@{}p{0.235\textwidth}p{0.595\textwidth}l@{}}
\toprule
Result & What we establish & Appendix, page\\
\midrule
\multicolumn{3}{@{}l}{\emph{Main results}}\\
Proposition~\ref{cor:shift} & The source adds $n_\star+O(1)$ examples in mean alignment. The limiting gain over selection peaks at equal accuracy. & \ref{app:use}, p.~\pageref{app:use}\\
Proposition~\ref{prop:rival} & At equal limiting alignment, the mixture and the larger sample match in precision without competitors. A single competitor gives the larger sample an advantage. & \ref{app:plane}, p.~\pageref{app:plane}\\
Theorem~\ref{thm:two} & When $B>a'(t_Q)$, a smaller weight helps retrieval before the weight best for estimation does. The optimal weight can jump at the first threshold. & \ref{app:pair}--\ref{app:twoproof}, p.~\pageref{app:pair}\\
Finite pool & We certify first gains at 9 and 24 places in Figure~\ref{fig:context}. A fixed mixture beats the list oracle at 16 and 32 places. & \ref{app:finitecalc}--\ref{app:finite}, p.~\pageref{app:finitecalc}\\
Weight selection & The observed cutoff gives a finite-sample precision guarantee without pool labels. In the limit the rule attains the best precision on the arc. & \ref{app:budgetrule}, p.~\pageref{app:budgetrule}\\
\midrule
\multicolumn{3}{@{}l}{\emph{Extensions and implementation}}\\
Noise and background & We bound the cost of estimating noise with a known background and correct for a shared estimated background. & \ref{app:rw}, p.~\pageref{app:rw}\\
Non-Gaussian samples & With a modified noise estimate, the projection error bound extends to symmetric noise or noise with a finite fourth moment. & \ref{app:robust}, p.~\pageref{app:robust}\\
\midrule
\multicolumn{3}{@{}l}{\emph{Experimental evidence}}\\
CLIP alignment & The ties range from 1.5 to 60.7 images across four datasets. Table~\ref{tab:clip} gives the gains over the oracle selector. & \ref{app:clipalign}, p.~\pageref{app:clipalign}\\
CLIP retrieval & Near the predicted ties, the mixture beats the list oracle on DTD and EuroSAT. The oracle wins on Flowers102. & \ref{app:cliplists}, p.~\pageref{app:cliplists}\\
EEG retrieval & Removing competitors reverses the top-five loss for all 28 participants. Table~\ref{tab:eegthresholds} compares the crossings with pilot forecasts. & \ref{app:eeg}, p.~\pageref{app:eeg}\\
Blog archives & Replacing half the posts moves the observed tie from 24.5 to 6.4 posts with MiniLM. & \ref{app:blogtie}, p.~\pageref{app:blogtie}\\
Biographical search & Removing sentences about the competing person closes most of the gap to a tuned weight. Removing as many unrelated sentences leaves it intact. & \ref{app:rwkuquality}, p.~\pageref{app:rwkuquality}\\
Text representations & The model predicts the direction of the shift in the tie across all 23 paired comparisons. & \ref{app:textties}, p.~\pageref{app:textties}\\
\bottomrule
\end{tabular}
\end{center}

\section{The Estimation Benchmark}\label{app:use}

The oracle selector and the plane oracle both know the target $u_\star$ on every draw. We first bound the gap to the latter in finite samples, then evaluate both benchmarks at the same signal strength.

\subsection{Estimating both coordinates in a random plane}\label{app:direction}

Put $\mu=\sqrt\kappa\,u_\star$, $p=d-1$, $\tau=\mu^\top u$, $\Theta=\mu-\tau u$ and $e=X_\perp/r$. Almost surely $(u,e)$ is an orthonormal basis of $S$. The projection $m=\Pi_S\mu$ has coordinates $(\tau,Y)$, where $Y=\Theta^\top e$. The second coordinate depends on the same data that we use to estimate it. The following direct calculation gives the projection error identity also used in \citet[Appendix~A.2]{aimoldin2026source}. We use it to compare $R$ with the projection of the true target onto $S$.

\begin{lemma}[Error in the plane]\label{lem:inplane}
For $p\ge3$, a fixed source $u$, and a constant $a_0>0$, write $b_0=Tu+(r-a_0/r)e$ and $\gamma=\E[1/r^2]$. Then
\[
 \E\|m-b_0\|^2=2+(p-2)\gamma+(a_0-(p-2))^2\gamma,\qquad
 \gamma\le 1/(p-2).
\]
Replacing $r-a_0/r$ by its positive part cannot increase this expectation. In particular, $D=\|\widehat b-m\|$ satisfies $\E D^2\le3$.
\end{lemma}
\begin{proof}
In the residual space let $z=X_\perp-\Theta\sim\mathcal N(0,I_p)$ and $W=z^\top e$. Then $Y=r-W$. Since $\nabla e=(I_p-ee^\top)/r$, we have $e^\top\nabla W=1$. Gaussian integration by parts with the fields $e/r$ and $We$ yields
\[
 \E[W/r]=(p-2)\gamma,\qquad
 \E W^2=1+(p-1)\E[W/r].
\]
These identities hold by first excluding the ball $r<\epsilon$. The boundary integrals vanish as $O(\epsilon^{p-2})$ or faster, and $r^{-2}$ is locally integrable for $p\ge3$.
The projection onto $u$ contributes one. Expanding $1+\E(W-a_0/r)^2$ gives the formula. For the bound, use $1/r^2=\int_0^\infty\exp(-tr^2)\,dt$ and the Gaussian integral to obtain
\[
 \gamma=\int_0^\infty (1+2t)^{-p/2}
   \exp\!\left(-\frac{t\|\Theta\|^2}{1+2t}\right)dt
 \le\int_0^\infty(1+2t)^{-p/2}\,dt=\frac1{p-2}.
\]
Conditional on $r$, the density of $e$ on the unit sphere is proportional to $\exp(r\Theta^\top e)$. Pairing $e$ with $-e$ shows that $\E[Y\mid r]\ge0$. Replacing a negative estimate by zero therefore reduces its conditional squared error. Take $a_0=p-2$ and divide by $n$ to get~\eqref{eq:planerisk}.
\end{proof}

\subsection{From projection error to alignment}\label{app:normalization}
Set $H=\|m\|$ and $L=H-m^\top R$. Then $H/\sqrt\kappa$ is the largest alignment among all unit directions in $S$, attained along $m$ whenever $H>0$. Since $R$ maximizes $v^\top\widehat b$ among these directions, $0\le L\le2D$. Matching lengths first gives a quadratic bound,
\[
 2HL=\|m-HR\|^2\le (D+|\|\widehat b\|-H|)^2\le4D^2 .
\]
Now $H\ge|\tau|=\sqrt\kappa\,|c|$. Thus, for every $d\ge4$ and $\kappa>0$,
\begin{equation}
 0\le A_{\rm plane}-A_R(n)=\E L/\sqrt\kappa
 \le \min\left\{2,\frac{2\sqrt3}{\sqrt\kappa},\frac{6}{|c|\kappa}\right\},
 \label{eq:planeupper}
\end{equation}
where we omit the last term at $c=0$.

\subsection{The value of combining rather than choosing}\label{app:shift}
\begin{proof}[Proof of Proposition~\ref{cor:shift}]
Hold $0<|c|<1$ and $\Delta>0$ fixed. We evaluate the sample and the best direction in its plane with the source to order $d^{-1}$. This precision matters because one extra example changes $x$ by $\Delta^2/d$.

Define $J=u_\star^\top X/\sqrt d$, $K=\|X\|^2/d$, $J_\perp=u_\star^\top X_\perp/\sqrt d$ and $K_\perp=r^2/d$. The two random alignments are
\[
 Q^\top u_\star=\frac{J}{\sqrt K},\qquad
 \frac{H}{\sqrt\kappa}=\sqrt{c^2+\frac{J_\perp^2}{K_\perp}}.
\]
The first pair of arguments has mean $(\sqrt{x},1+x)$. The second has mean
$(\sqrt{x}(1-c^2),1+x(1-c^2)-1/d)$. Their variances, in order, are
\[
 d^{-1},\quad (2+4x)/d,\quad (1-c^2)/d,\quad
 [2(1-1/d)+4x(1-c^2)]/d .
\]
On compact subintervals of $0<x<\infty$ the two functions have uniformly bounded first and second derivatives in a fixed neighborhood of their respective means for all large $d$. The chance of leaving that neighborhood is $O(d^{-1})$ by Chebyshev. Both alignments are bounded by one in magnitude, and the expected absolute linear term on the exceptional event is $O(d^{-1})$ by Cauchy--Schwarz. Thus replacing the arguments by their means incurs $O(d^{-1})$ error in expectation by Taylor expansion. We get
\[
 A_Q(n)=q(x)+O(d^{-1}),\qquad
 A_{\rm plane}=\sqrt{c^2+\frac{x(1-c^2)^2}{1+x(1-c^2)}}+O(d^{-1})
              =q(x+s)+O(d^{-1}).
\]
Equation~\eqref{eq:planeupper} transfers the second expansion to $A_R(n)$.

For any real $m\ge0$, take $\kappa=m\Delta^2$ in the definition of $Q$. For any fixed Gaussian noise vector with nonzero component perpendicular to $u_\star$, the sample cosine is continuous and strictly increasing in $m$. Its expectation goes from zero to one by symmetry and bounded convergence. Thus $N_A$ exists and is unique for all sufficiently large $d$. To invert uniformly, choose a compact interval in $(0,\infty)$ containing all $x+s$ in its interior with positive distance to either endpoint. The expansion for $A_Q$ at the endpoints puts $N_A\Delta^2/d$ in this interval. Since $q'$ is bounded below there by a positive constant, $N_A\Delta^2/d=x+s+O(d^{-1})$. This gives $N_A=n+n_\star+O(1)$.

Finally $Q^\top u_\star\to q(x_0)$ in probability when $x\to x_0>0$. Bounded convergence in mean gives $A_{\rm pick}\to\max\{q(x_0),q(s)\}$. Subtracting this maximum from $q(x_0+s)$ leaves a strictly positive difference. It increases below $s$ and decreases above $s$ because $q'$ is strictly decreasing. Its peak is $q(2s)-q(s)$. The rule recovers all but an $O(d^{-1})$ fraction of the plane oracle's gain over the selector. This follows by dividing~\eqref{eq:planeupper} by $A_{\rm plane}-A_{\rm pick}$, which has a strictly positive limit for each fixed $x_0>0$.
\end{proof}

\para{Coordinates for retrieval.}
For $x\to x_0>0$ and $0<c<1$, the moment bounds above and $T/\sqrt\kappa\to c$ give, in probability,
\[
 u^\top Q\to cq(x_0)=t_Q,\qquad
 u_\star^\top e=\frac{J_\perp}{\sqrt{K_\perp}}\to
 \frac{\sqrt{x_0}(1-c^2)}{\sqrt{1+x_0(1-c^2)}}=\xi .
\]
The coordinates of $\Pi_S u_\star$ in $(u,e)$ thus tend to $(c,\xi)$. Since $\E D^2\le3$, the coordinates of $\widehat b/\sqrt\kappa$ have the same limit.

\section{When Estimation Gains Transfer to Retrieval}\label{app:plane}
\subsection{How the cutoff responds to a change in scores}
Choose the direction independently of a fresh pool with $h$ targets, $g$ competitors and $M-h-g$ background records. Let $1\le h,f<M$ and $0\le g\le M-h$. Scores are independent normals with respective means $a,b,0$ and unit variance. Write $F_f(a,b)$ for expected precision and $\phi$ for the standard normal density.

Remove one target and let $D_f$ be the $f$th largest of the remaining $M-1$ scores. By exchangeability of the targets,
\[
 F_f(a,b)=\frac hf\,\E\Phi(a-D_f).
\]
Couple all scores by common standard normal noises as $a,b$ vary. The order statistic is Lipschitz and there are no ties almost surely at a fixed pair of means. Let $J_f$ denote the group attaining the cutoff among the remaining records, with labels $\mathrm T,\mathrm C,0$ for targets, competitors and background. Differentiating under the expectation gives
\[
 \partial_a F_f=\frac hf\,\E\!\left[\phi(a-D_f)\ind\{J_f\ne\mathrm T\}\right],\qquad
 \partial_b F_f=-\frac hf\,\E\!\left[\phi(a-D_f)\ind\{J_f=\mathrm C\}\right].
\]
The term for another target cancels because all target scores move together. The formulas hold at every fixed $(a,b)$ by dominated convergence, since moving a group by $\epsilon$ moves the cutoff by at most $|\epsilon|$. Every nonempty group among the remaining records has positive probability of supplying the cutoff.

\begin{lemma}[Precision without competitors]\label{lem:transfer}
Let $g=0$, $F(a)=F_f(a,0)$ and $L=h/(f\sqrt{2\pi})$. Choose all directions before drawing the pool.

\textup{(i)} $F$ is strictly increasing and $L$-Lipschitz. For $d\ge4$ and a fixed source, the plane oracle's advantage over $R$ in expected precision is at most $L\Delta$ times the right side of~\eqref{eq:planeupper}.

\textup{(ii)} Fix $M,h,f,\Delta$ and $0<|c|<1$. As $d\to\infty$ with $\kappa/d\to s=c^2/(1-c^2)$, this advantage is $O(d^{-1})$. The gain of $R$ over the oracle selector in expected precision converges to
\[
 F\!\left(\Delta |c|\sqrt{2/(1+c^2)}\right)-F(\Delta |c|)>0.
\]
\end{lemma}
\begin{proof}
The derivative above lies in $(0,L]$ since $M>h$. Conditional on the sample, the plane oracle maximizes the mean target score. Apply the Lipschitz bound before taking expectations and use~\eqref{eq:planeupper}. The same argument with Corollary~\ref{cor:rwrun} covers the continuous rule with estimated noise and known background.

For $c\ne0$ the bound in (i) is at most $6L\Delta/(|c|\kappa)$. At the crossover the sample cosine and its maximum with $|c|$ converge in probability to $q(s)=|c|$. The cosine of $R$ converges to $q(2s)$ by Appendix~\ref{app:shift}, orienting $u$ so that $c>0$. Continuity and boundedness of $F$ give the limit, and strict increase gives its sign.
\end{proof}

\subsection{Giving the mixture the true target}\label{app:oracletransfer}

\begin{corollary}[Precision of the best direction for estimation]\label{cor:direct}
Let $d\ge4$, $0<|c|<1$, $B>0$, and $L_f=h/(f\sqrt{2\pi})$. Draw a fresh pool with fixed counts as in Appendix~\ref{app:plane}. Let $v_\star=\Pi_S u_\star/\|\Pi_S u_\star\|$, chosen before the pool is drawn, and let $P(v)$ denote the expected precision when ranking by $v$, averaging over the sample and pool. Then
\[
 \big|P(v_\star)-P(R)\big|
 \le L_f(\Delta+B)\sqrt{\frac{12}{c^2\kappa}}.
\]
In particular, for fixed $M,h,g,f,B$ under Proposition~\ref{cor:shift}, replacing $R$ by the best direction in its plane for estimation leaves the limiting precision unchanged.
\end{corollary}
\begin{proof}
On every draw, $v_\star^\top u_\star-R^\top u_\star=
\|\Pi_S u_\star\|\|v_\star-R\|^2/2$. Since $\|\Pi_S u_\star\|\ge |c|$, equation~\eqref{eq:planeupper} yields
$\E\|v_\star-R\|^2\le12/(c^2\kappa)$. Conditional on both directions, the expected precisions are $F_f$ evaluated at their respective pairs of mean scores. Both partial derivatives above have absolute value at most $L_f$. The two target means differ by at most $\Delta\|v_\star-R\|$ and the two competitor means by at most $B\|v_\star-R\|$. Apply the mean value bound and Cauchy--Schwarz.
\end{proof}

Without competitors, the sharper $O(d^{-1})$ bound in Lemma~\ref{lem:transfer}(ii) uses the fact that changing direction at the alignment maximum costs only a second-order change in mean target score. The competitor score can change to first order.

\subsection{Matching target scores in the presence of competitors}\label{app:rival}

Under the assumptions of Proposition~\ref{prop:rival}, put $A=q(x_0+s)$. The score means converge in probability to
\[
\begin{array}{lcc}
 &\text{Target}&\text{Competitor}\\
 Q\text{ with }n+n_\star\text{ examples}&\Delta A&BcA\\
 R\text{ with }n\text{ examples}&\Delta A&Bc/A .
\end{array}
\]
We also compare the equivalent sample sizes. Without competitors, $N_P/n$ and $N_A/n$ have the same limit. For $g>0$, if $\Delta>Bc$ and the limiting precision of $R$ lies strictly inside the limiting range for $Q$, then $\lim N_P/n<\lim N_A/n$.

\begin{proof}[Proof of Proposition~\ref{prop:rival} and the sample size comparison]
By Appendix~\ref{app:shift}, the coordinates of $\widehat b/\sqrt\kappa$ converge in probability to $(c,\xi)$, whose length is $A=\sqrt{c^2+\xi^2}$. Normalizing and taking inner products with the target and the source gives
\[
 R^\top u_\star\to (c^2+\xi^2)/A=A,\qquad R^\top u\to c/A.
\]

For a sample of size $m$ with $m\Delta^2/d\to y$, the corresponding limits are $q(y)$ and $c q(y)$, directly from $X=\sqrt m\,\Delta u_\star+Z$. This holds also at $y=0,\infty$ with $q(0)=0$ and $q(\infty)=1$. Setting $m=n+n_\star$ proves the table of score means.

By the derivative formula above, $\partial_b F_f<0$ for $g>0$. Boundedness and continuity of $F_f$ transfer convergence of the conditional means to convergence of expected precision. The difference $Bc/A-BcA>0$ proves the strict comparison.

For inversion, define $H(t)=F_f(\Delta t,Bct)$ on $[0,1]$. If $g=0$ or $\Delta>Bc$, the derivative above gives $H'(t)>0$ because $h<M$. For $g=0$ the limiting match occurs at $t=A$. For $g>0$ and $\Delta>Bc$, if $F_f(\Delta A,Bc/A)$ lies strictly between $H(0)$ and $H(1)$, the solution $t_0$ of $H(t_0)=F_f(\Delta A,Bc/A)$ satisfies $0<t_0<A$.

In both cases put $I(t)=t^2/(1-t^2)$. Continuity of the finite-dimensional sample curve and a bracket around $I(t_0)$ give exact matches at all sufficiently large $d$, taking $t_0=A$ when $g=0$. Every sequence of matches satisfies $N_P\Delta^2/d\to I(t_0)$. Indeed any subsequential limit $y$ in $[0,\infty]$ must satisfy $H(q(y))=H(t_0)$ by the same convergence argument. Thus $N_P/n\to I(t_0)/x_0$, equal to $1+s/x_0$ without competitors and strictly smaller in the stated case with competitors. The limiting ratio is unambiguous even if a finite-dimensional inverse has multiple branches.
\end{proof}

\para{Giving more credit to earlier ranks.}
Let $Y_{(r)}$ indicate a target at rank $r$ and let $S_f=\sum_{r=1}^f Y_{(r)}$ count targets in the first $f$ places. For fixed weights $w_1\ge\cdots\ge w_M$,
\[
 \sum_{r=1}^M w_rY_{(r)}
 = w_M h+\sum_{f=1}^{M-1}(w_f-w_{f+1})S_f .
\]
Each $S_f$ is $f$ times precision at $f$ places. Its coefficient is nonnegative, and at least one is positive for nonconstant weights. Proposition~\ref{prop:rival} thus gives equal limiting expectations without competitors and a strict advantage for the larger sample with competitors. Binary normalized discounted cumulative gain (NDCG) weights each target by $1/\log(1+r)$ up to the cutoff and zero thereafter, then divides by the ideal discounted count. With $w_r=M-r$, each target contributes the number of records it outranks. Subtract the $\binom{h}{2}$ pairs of targets and divide by $h(M-h)$ to obtain ROC AUC.

\para{A small reduction in weight.}
With limiting directions as in~\eqref{eq:arc} and a finite pool, let $P_f(t)=F_f(a(t),Bt)$. At the alignment optimum $t_R$, $a'(t_R)=0$. Hence for every $g>0$ and every $1\le f<M$,
\[
 P_f'(t_R)=B\,\partial_b F_f(a(t_R),Bt_R)<0.
\]
A small step toward the sample improves precision. Appendix~\ref{app:pair} compares the full curves to determine when such a mixture beats the sample itself. We first explain why restricting the query to a single direction matters.

\subsection{Why a single ranking need not work for every budget}\label{app:odds}

For a fixed pool, let $p_i$ be the probability that record $i$ is relevant conditional on all observations. The conditional expected number of hits in a list $\mathcal L$ is $\sum_{i\in\mathcal L}p_i$. Sorting the $p_i$ therefore works simultaneously for all list lengths, even if the labels depend on one another.

To see why a single vector query can behave differently, take the population model with independent labels of probabilities $\pi_T,\pi_C,\pi_0$. With the group parameters known, the posterior log odds of relevance for a record $y$ are
\[
 \log\pi_T+\theta^\top y-\Delta^2/2
 -\log\!\left(\pi_0+\pi_C\exp(Bu^\top y-B^2/2)\right).
\]
This follows by dividing the target density and both terms of the non-target density by the standard Gaussian density. Without competitors the ranking depends only on the target score. With positive background and competitor fractions and $0<c<1$, the two projections can take arbitrary pairs of values. The derivative of the log odds with respect to $u^\top y$ at fixed $\theta^\top y$ varies with $u^\top y$, so level sets are curved. A linear combination uses the same coefficient for the source at all scores. Theorem~\ref{thm:two} describes how the optimal coefficient on the arc changes with the budget. This odds formula is for the population mixture. The finite-pool calculations below condition on fixed group counts.

\section{Two Thresholds for Retrieval}\label{app:equiv}
We first let the dimension grow to identify the score means. We then let the pool grow at fixed score distributions to obtain the population thresholds. The finite example keeps the limiting directions and integrates at the original pool size.

\subsection{The crossing between two fixed strategies}\label{app:pair}
\begin{lemma}[One crossing for two fixed directions]\label{thm:critical}
Suppose the three groups have independent Gaussian scores of unit variance within each strategy. Their proportions tend to positive $\pi_T,\pi_C,\pi_0$ and $f/M\to\alpha\in(0,1)$. For $j\in\{Q,R\}$ let $a_j,b_j,0$ be the mean scores of targets, competitors and background records, and $m_j=a_j-b_j$. If $m_R<m_Q\le a_Q<a_R$, then limiting precision for $Q$ is higher below a unique $\alpha_\star$ and lower above it. The limiting precisions coincide at $\alpha_\star$.
\end{lemma}

Write $\alpha_j(z)=\pi_T\bar\Phi(z)+\pi_0\bar\Phi(z+a_j)+\pi_C\bar\Phi(z+m_j)$. Subtracting these two masses shows that equal recall at equal budget requires
\begin{equation}
 \pi_0\int_{a_Q}^{a_R}\phi(z+t)\,dt
 =\pi_C\int_{m_R}^{m_Q}\phi(z+t)\,dt .
 \label{eq:balance}
\end{equation}
The root $z_\star$ gives $\alpha_\star=\alpha_Q(z_\star)$.
\begin{proof}[Proof of Lemma~\ref{thm:critical}]
Within each strategy the group survival functions converge uniformly almost surely to their Gaussian limits by the empirical distribution theorem. Since the group fractions converge, the overall survival function converges uniformly as well. Its limit is continuous and strictly decreasing from one to zero. The empirical score cutoff therefore converges to the unique population cutoff at tail mass $\alpha$. The fraction of targets above that cutoff converges to the corresponding population recall. Ties have probability zero. These claims hold jointly for the two strategies even if they score the same records. Boundedness gives the same limits for expected precision.

At cutoff $a_j+z$ the population recall is $\bar\Phi(z)$ and the total mass retrieved is $\alpha_j(z)$ defined above. Write $L(z)$ and $D(z)$ for the left and right sides of~\eqref{eq:balance}. Then $\alpha_R(z)-\alpha_Q(z)=D(z)-L(z)$. For an interval $J$, let $\overline t_J(z)$ be the mean of $t$ with density proportional to $\phi(z+t)$ on $J$. Differentiation gives
\[
 \frac{d}{dz}\log\frac{L(z)}{D(z)}
 =\overline t_{[m_R,m_Q]}(z)-\overline t_{[a_Q,a_R]}(z)<0.
\]
Both intervals have positive length and their interiors are ordered. In the ratio, the common factor $\phi(z)$ cancels, leaving integrands $\exp(-zt-t^2/2)$. As $z\to+\infty$ a subinterval strictly below $a_Q$ in the denominator dominates the numerator, giving limit zero. As $z\to-\infty$ a subinterval strictly above $m_Q$ in the numerator gives limit infinity. This proves existence and uniqueness of $z_\star$.

For $z>z_\star$, $\alpha_R(z)>\alpha_Q(z)$, so the combination needs a larger budget to attain that recall. For $\alpha<\alpha_\star$ take $z$ satisfying $\alpha_Q(z)=\alpha$. Then $z>z_\star$ and the combination attains strictly smaller recall at $\alpha$. The inequalities reverse above $\alpha_\star$. Multiplying recall by $\pi_T/\alpha$ gives precision at the common budget. The lemma describes proportional budgets. It does not require that every finite pool have a unique crossing.
\end{proof}

\subsection{Optimal combinations along the arc}\label{app:twoproof}
\para{Limiting geometry.}
In the Gaussian model of Section~\ref{sec:setup}, fix $0<c<1$, $\Delta>0$ and let $x=\kappa/d\to x_0\in(0,\infty)$. By Appendix~\ref{app:shift}, $q_d=u^\top Q\to t_Q=cq(x_0)>0$ and $u_\star^\top e\to\xi$ in probability. The coordinates of $\widehat b/\sqrt n$ tend to $\Delta(c,\xi)$. Thus $u^\top R\to t_R=c/\sqrt{c^2+\xi^2}$, the maximizer of the limiting target shift $a(t)=\Delta(ct+\xi\sqrt{1-t^2})$.

Positive rescaling of the inputs changes the interpolation coefficients but preserves the arc. Indeed, for mixture $(1-\lambda)X/\|X\|+\lambda u$, $0\le\lambda<1$, the ratio of the $u$ and $e$ coordinates is $(q_d+\lambda/(1-\lambda))/\sqrt{1-q_d^2}$, strictly increasing in $\lambda$.

\begin{proof}[Proof of Theorem~\ref{thm:two}]
For each $t$ let $z_\alpha(t)$ be the unique solution of $F(t,z)=\alpha$ in~\eqref{eq:poolmass}. Then
\[
 P_\alpha(t)=\frac{\pi_T}{\alpha}\bar\Phi(z_\alpha(t)).
\]
The function $F_\ast(z)=\min_{t_Q\le t\le1} F(t,z)$ is continuous by compactness, is strictly decreasing by evaluating at a minimizer for the smaller $z$, and has limits one and zero by uniformity of the Gaussian tails. At $F_\ast(z)=\alpha$, the minimizers of $F(\cdot,z)$ are exactly the maximizers of $P_\alpha$.

Put $p(t)=a'(t)$. We have $a''(t)=-\Delta\xi/(1-t^2)^{3/2}<0$ and $p(t_Q)=\Delta c/(1+x_0(1-c^2))$. Thus $0<p(t)<B$ for $t_Q\le t<t_R$, and $p(t_R)=0$. Every ordered pair between $t_Q$ and $t_R$ satisfies Lemma~\ref{thm:critical}, with the smaller projection playing the role of $Q$. Every $t>t_R$ is worse than $t_R$ since both $a$ and $m$ are then smaller. For $t\le t_R$,
\begin{equation}
 F_t(t,z)=-\pi_0p(t)\phi(z+a(t))+\pi_C(B-p(t))\phi(z+m(t)).
 \label{eq:massder}
\end{equation}
In particular $F_t(t_R,z)>0$ at any finite $z$. On $[t_Q,t_R)$ the derivative has the sign of $z-Z(t)$, where
\begin{equation}
 L(t)=\log\frac{\pi_0 p(t)}{\pi_C(B-p(t))},\qquad
 Z(t)=\frac{L(t)}{Bt}+\frac{Bt}{2}-a(t).
 \label{eq:criticalz}
\end{equation}
This follows by taking the ratio of the two densities in~\eqref{eq:massder}. The continuous function $Z$ tends to $-\infty$ near $t_R$. For $z>\sup Z$ the unique optimum is $t_Q$. Conversely, if $B\le p(t_Q)$ then $F_t(t_Q,z)<0$ for every finite $z$, and arbitrarily small positive weights help at every interior budget.

Under the stated strict conflict, let $\alpha_{s,t}$ be the pairwise crossing for $t_Q\le s<t\le t_R$. Define
\[
 \alpha_{\rm JS}=\alpha_{t_Q,t_R},\qquad
 \alpha_{\rm use}=\inf_{t_Q<t\le t_R}\alpha_{t_Q,t}.
\]
The preceding small-budget argument gives $\alpha_{\rm use}>0$. Below the infimum every competing direction loses to $t_Q$. At the infimum none wins, and above it at least one wins. At $\alpha_{\rm JS}$ a small move to the left of $t_R$ improves on both tied strategies by~\eqref{eq:massder}. By continuity it also improves on them at a slightly smaller budget. Thus $\alpha_{\rm use}<\alpha_{\rm JS}$. Since $t_R$ beats the source at every interior budget and is never optimal, all optima above $\alpha_{\rm use}$ are interior and beat both inputs.

\looseness=-1 A smaller optimal projection at a larger budget would contradict Lemma~\ref{thm:critical} applied to the two optima. Each interior optimum requires $z=Z(t)$, hence fixes $\alpha=F(t,Z(t))$. It cannot recur at another budget. Finally, as $z\to-\infty$, the derivative in~\eqref{eq:massder} is negative throughout $[t_Q,t_R-\epsilon]$ for each fixed $\epsilon>0$ with nonempty interval, so the optima tend to $t_R$.
\end{proof}

\para{The same thresholds for binary NDCG.}
With logarithmic discounts and $f/M\to\alpha\in(0,1)$, limiting NDCG equals $\alpha P_\alpha(t)/\min\{\alpha,\pi_T\}$, as in \citet[Theorem~12]{wang2013ndcg}. To see this for our pool, multiply each discount through rank $f$ by $\log M$, which cancels in the ratio. The first $M/(\log M)^2$ scaled discounts sum to $o(M)$ and the rest equal $1+o(1)$ uniformly. Thus the discounted target count is $S_f+o(M)$ for every ranking and the ideal count is $\min\{f,h\}+o(M)$. The positive factor is independent of $t$, preserving both thresholds and all optimal weights in Theorem~\ref{thm:two}.

\para{The list oracle in the large-pool limit.}
By the fixed-direction argument, the realized precisions of the two input lists converge jointly in probability to $P_\alpha(t_Q)$ and $P_\alpha(1)$. Their maximum is bounded by one. Hence the expected precision of the list oracle converges to $\max\{P_\alpha(t_Q),P_\alpha(1)\}$ even when both lists use the same pool.

\para{When the local condition gives the global optimum.}
If $Z$ decreases strictly, then $\alpha_{\rm use}=F(t_Q,Z(t_Q))$. At $z\ge Z(t_Q)$ the derivative in~\eqref{eq:massder} is positive on $(t_Q,t_R]$. Otherwise it changes sign once from negative to positive at $Z(t)=z$. The unique interior solution therefore satisfies
\begin{equation}
 F(t,Z(t))=\alpha .
 \label{eq:bestt}
\end{equation}
The left side equals $F_\ast(Z(t))$ and rises continuously from $\alpha_{\rm use}$ to one. An interior weight solves
\[
 a'(t)=B\frac{\pi_C\phi(z+m(t))}
 {\pi_0\phi(z+a(t))+\pi_C\phi(z+m(t))}.
\]
The fraction is the share of competitors in the density of non-target scores at the cutoff. It can be large even when competitors form a small fraction of the pool.

\para{Population thresholds in Figure~\ref{fig:thresholds}.}
At $x_0=1$, $c=1/\sqrt2$, $\Delta=B=4$ and $(\pi_T,\pi_C,\pi_0)=(.01,.01,.98)$, we have $t_Q=1/2$, $t_R=\sqrt3/2$, $a(t)=4(t/\sqrt2+\sqrt{(1-t^2)/6})$ and $p(t_Q)=4\sqrt2/3<4$. On $[t_Q,t_R)$, put $p=p(t)$, so $L=\log(98p/(4-p))$. Differentiating~\eqref{eq:criticalz}, using $\log y\ge1-1/y$ and $p(2-p)\le1$, gives
\[
 4t^2 p Z'(t)=\frac{4t a''(t)}{4-p}-pL+4t^2p(2-p)
 < -t|a''(t)|+\frac4{98}+4t^2.
\]
The function $t(1-t^2)^{3/2}$ attains its maximum at $1/2$, so $t|a''(t)|/(4t^2)\ge16/(9\sqrt2)>5/4$. The upper bound is less than $-t^2+4/98<0$. Thus the global optimum is unique. Let $t_\alpha$ denote the optimal projection at fraction $\alpha$. Equations~\eqref{eq:criticalz}, \eqref{eq:balance} and~\eqref{eq:bestt} yield
\[
 1600\alpha_{\rm use}=8.160089,\qquad 1600\alpha_{\rm JS}=22.925050,\qquad
 t_{16/1600}=0.604725,\qquad t_{32/1600}=0.789603
\]
to six decimals. Figure~\ref{fig:thresholds} shows the population solution as a convex weight on the two unit inputs. Solving the coordinate ratio above gives $\lambda=w/(1+w)$, with $w=t\sqrt{(1-t_Q^2)/(1-t^2)}-t_Q$. Thus $t_R$ gives $\lambda=1/2$ and $t=0.604725$ gives $\lambda\simeq0.13612$ in Figure~\ref{fig:thresholds}.

\para{When the optimal weight jumps.}
Suppose $Z'(t_Q)>0$ under the conflict condition $B>p(t_Q)$. At $z_0=Z(t_Q)$, the derivative $F_t(t,z_0)$ is negative immediately to the right of $t_Q$. A mixture therefore attains the same recall with fewer places than the sample, so $\alpha_{\rm use}<F(t_Q,z_0)$.

At the first threshold, let $z_\ast$ satisfy $F(t_Q,z_\ast)=\alpha_{\rm use}$. Since $F$ decreases in $z$, we have $z_\ast>z_0$ and hence $F_t(t_Q,z_\ast)>0$. By continuity, $F_t(t,z)>0$ throughout a fixed interval $[t_Q,t_Q+\epsilon]$ for all $z$ near $z_\ast$. For budgets just above $\alpha_{\rm use}$, take $z=z_\alpha(t_Q)$. Every $t$ in $(t_Q,t_Q+\epsilon]$ then requires more places than the sample for the same recall and thus has lower precision at that budget. Yet some mixture beats the sample by Theorem~\ref{thm:two}(i). Every optimal projection must therefore exceed $t_Q+\epsilon$, so the optimal source weight jumps away from zero.

For an example, keep the parameters of Figure~\ref{fig:thresholds} and increase only the competitor strength $B$ from 4 to 9. Differentiating~\eqref{eq:criticalz} gives
\[
 Z'(t_Q)=\frac{p'(t_Q)}{t_Qp(t_Q)(9-p(t_Q))}
 -\frac{L(t_Q)}{9t_Q^2}+\frac92-p(t_Q)>0,
\]
since $t_Q=1/2$, $p(t_Q)=4\sqrt2/3$, $p'(t_Q)=-16\sqrt2/9$ and $L(t_Q)=\log(98p(t_Q)/(9-p(t_Q)))<3.4$.

The same parameters illustrate the risk of testing only small weights in a finite pool. With 16 targets and 16 competitors among 1,600 records, the calculation in Appendix~\ref{app:finitecalc} gives $28.05\%$ expected precision at 23 places for the sample alone. Source weights of $10\%$ and $25\%$ lower it to $27.51\%$ and $27.82\%$, respectively. Equal weights raise it to $28.46\%$.

\subsection{Evaluating the finite pool in Figure~\ref{fig:context}}\label{app:finitecalc}
Given a target score $y$, let $T,C,D$ count the other targets, competitors and background records above it. Conditional on $y$, these counts are independent, with $N=M-h-g$ and
\[
 T\sim\operatorname{Bin}(h-1,\bar\Phi(y-a)),\quad
 C\sim\operatorname{Bin}(g,\bar\Phi(y-b)),\quad
 D\sim\operatorname{Bin}(N,\bar\Phi(y)).
\]
A target enters the list if at most $f-1$ other scores exceed its score. By exchangeability,
\begin{equation}
 F_f(a,b)=\frac hf\int_{\R}\phi(y-a)\Prb(T+C+D\le f-1\mid y)\,dy .
 \label{eq:rankmass}
\end{equation}
Writing $z=y-a$, we convolve the first two mass functions and use the background binomial distribution function for the remaining places. Figure~\ref{fig:context} and Table~\ref{tab:equiv} use $h=16$, $M=1600$, $x_0=s=1$ and $\Delta=B=4$. For a sample of size $\rho n$ the limiting means are $(4q(\rho),2\sqrt2\,q(\rho))$. For equal weights they are $(4\sqrt{2/3},2\sqrt3)$. For the dashed curve in Figure~\ref{fig:context}d, we maximize expected precision at each list length over 61 equally spaced projections on $[t_Q,t_R]$. For each curve we solve for the ratio $\rho=N_P/n$ at equal precision. Gaussian tails beyond $[-10,10]$ contribute at most $2(h/f)\bar\Phi(10)$. Gauss--Legendre quadrature with 510 and 940 nodes agrees to the reported precision.

\begin{table}[ht]
\centering
\caption{\textbf{Competition changes the effective size of the sample at a fixed source angle.} Finite-pool integrals for Figure~\ref{fig:context}. $Q$ uses the original sample and $R$ combines it with the source. The two rightmost columns give equivalent sizes relative to $n$.}\label{tab:equiv}
\begin{tabular}{rrrrrr}
\toprule
Competitors $g$ & Budget $f$ & $P_Q$ $\uparrow$ & $P_R$ $\uparrow$ & $N_A/n$ $\uparrow$ & $N_P/n$ $\uparrow$\\
\midrule
 0 &16&0.5784&0.7000&2.00&2.000\\
 8 &16&0.5473&0.5712&2.00&1.139\\
16 &16&0.5178&0.4425&2.00&0.667\\
32 &16&0.4652&0.2838&2.00&0.341\\
16 &32&0.3440&0.3730&2.00&1.370\\
\bottomrule
\end{tabular}
\end{table}
With $g=16$, $(a_Q,b_Q)=(2\sqrt2,2)$ and $(a_R,b_R)=(4\sqrt{2/3},2\sqrt3)$ satisfy Lemma~\ref{thm:critical}. Using the specified group fractions as population proportions gives $M\alpha_\star=22.925$. The finite-pool precision difference $P_R-P_Q$ is $-0.00078$ at $f=23$ and $0.00543$ at $f=24$. The population calculation supplies an approximation, while the binomial integral determines the first integer win.

\subsection{Two thresholds and a list oracle in a finite pool}\label{app:finite}
We keep the high-dimensional score means of Figure~\ref{fig:context} and take exactly $h=g=16$ targets and competitors, $N=1568$ background records and $M=h+g+N$. Let $P_f(t)$ be the expected precision of a deterministic projection $t$ chosen before the pool is drawn.

\begin{proposition}[First integer gains]\label{prop:integer}
For $1\le f\le8$, the sample uniquely maximizes $P_f$ on $[t_Q,1]$. At each $9\le f<M$, an interior mixture beats both inputs and $R$. The rule $R$ loses to the sample at $1\le f\le23$ and wins at $24\le f<M$. At $f=16,32$ a fixed mixture beats the expected precision of a selector that sees the labels and takes the better of the two realized input lists.
\end{proposition}

\begin{proof}[Proof by interval integration]
Use $P_f(t)=F_f(a(t),Bt)$ in~\eqref{eq:rankmass}. We suppress conditioning on $y$ in the count probabilities. A minus subscript reduces the number of trials by one.
Change variables to $z=y-a$ before differentiating. This keeps the target noise distribution fixed. The derivative of the probability of at most $f-1$ successes with respect to one Bernoulli probability is minus the probability of exactly $f-1$ successes among all other trials. On $[t_Q,t_R]$ the differentiated integrand is bounded by a constant times $\phi(z)$. Returning to $y$ gives
\begin{align*}
 P_f'(t)&=\frac hf\{N a'(t) I_0-g(B-a'(t))I_C\},\\
 I_0&=\int_{\R}\phi(y-a)\phi(y)\Prb(T+C+D_-=f-1)\,dy,\\
 I_C&=\int_{\R}\phi(y-a)\phi(y-b)\Prb(T+C_-+D=f-1)\,dy .
\end{align*}
Both integrals are positive for $f<M$. Thus $P_f'(t_R)<0$ and thereafter both margins decrease up to the source. Also $P_f(t_Q)>P_f(1)$ because $a(t_Q)=a(1)$ and $b(t_Q)<b(1)$.

The interval calculation below gives $P_f'(t)<0$ on the whole interval $[t_Q,t_R]$ for $1\le f\le8$. At $t_Q$ the derivative is positive for every $9\le f\le23$. The derivatives at 8 and 9 are $-0.0005514$ and $0.0518677$ to seven decimal places. For all $f=1,\ldots,1599$, the sign of $P_f(t_R)-P_f(t_Q)$ is negative up to 23 and positive thereafter. At 23 it lies in $[-0.000777912,-0.000777911]$ and at 24 in $[0.005430666,0.005430667]$. Together with the negative derivative at $t_R$, these signs locate the first two integer gains without optimizing the finite curve on a discrete weight grid.

\para{An upper bound for the list oracle.}
Let $N_v$ count the targets in the top $f$ records ranked by direction $v$. The sample and the oriented source give counts $N_Q$ and $N_u$, respectively. The list oracle takes one complete list. For any dependence between lists, summing the union bounds on their tails gives
\[
 \frac1f\E\max(N_Q,N_u)
 \le U_f=\frac1f\sum_{k=1}^{\min(h,f)}\min\{1,\Prb(N_Q\ge k)+\Prb(N_u\ge k)\}.
\]
For a query $v(t)$, condition on the $k$th highest target score. Its density is $h\phi(y-a)\Prb(T=k-1)$. At most $f-k$ non-targets can precede it for at least $k$ targets to enter the list. Consequently
\begin{equation}
 \Prb(N_{v(t)}\ge k)=h\int_{\R}\phi(y-a)\Prb(T=k-1)\Prb(C+D\le f-k)\,dy .
 \label{eq:oracletails}
\end{equation}
For each length $f$ in Table~\ref{tab:certified}, let $t_f^\circ$ be the population optimum $t_{f/1600}$ rounded to six decimals. We fix this rounded projection before drawing the pool. At 16 and 32 the gains over the upper bounds exceed 0.568 and 0.883 percentage points, respectively. This comparison requires no assumption about the correlation between the lists.

\begin{table}[!htbp]
\centering\small
\caption{\textbf{A fixed mixture beats even the upper bound on list selection at 16 and 32 places.} Expected precision in the finite example. Bounds are rounded up, other precisions to the nearest displayed digit. The rightmost column uses the known population model.}\label{tab:certified}
\begin{tabular}{rrrrrrr}
\toprule
$f$ & $t_f^\circ$ & Sample $\uparrow$ & Source $\uparrow$ & Oracle bound $U_f$ $\uparrow$ & $R$ $\uparrow$ & Mixture $\uparrow$\\
\midrule
8  & 0.500000 & 0.669180 & 0.165909 & 0.673654 & 0.433929 & 0.669180\\
16 & 0.604725 & 0.517772 & 0.262433 & 0.524554 & 0.442455 & 0.530241\\
32 & 0.789603 & 0.344010 & 0.298663 & 0.367415 & 0.373034 & 0.376251\\
\bottomrule
\end{tabular}
\end{table}

\para{Quadrature error.}
For each of the four integrands $w$ in~\eqref{eq:rankmass}, $I_0,I_C$ and~\eqref{eq:oracletails}, keeping $h/f$ outside, the entire extension satisfies
\[
 |w(y+is)|\le16\,e^{Ms^2/2}\phi(y-a).
\]
A Gaussian density gains a modulus factor $e^{s^2/2}$. Integrating along horizontal rays bounds either Gaussian tail by the same factor times its real value. The expansion over successes and failures has nonnegative coefficients. Each term has $M$ factors including the densities. On the real line the event probability and the additional density are bounded by one. The factor 16 covers~\eqref{eq:oracletails}.

With Fourier kernel $e^{-i\omega y}$, shifting the contour by $-i\omega/M$ gives $|\widehat w(\omega)|\le16 e^{-\omega^2/(2M)}$. The envelope controls the vertical edges and the real integrands are rapidly decreasing with all derivatives. Poisson summation bounds the error of the infinite trapezoidal rule with step $1/L$, $L=64$, by
\[
 32\sum_{j\ge1}e^{-2\pi^2L^2j^2/M}
 \le \frac{32e^{-2\pi^2L^2/M}}{1-e^{-2\pi^2L^2/M}}<4\cdot10^{-21}.
\]
We retain every node in $[-10,14]$ with full weight. Since $0\le a\le4$, monotonicity on the omitted tails bounds their discrete contribution by $32\bar\Phi(10)<3\cdot10^{-22}$. We add $[-10^{-19},10^{-19}]$ to each integral before multiplying by external factors.

\para{Certifying the signs.}
For $f\le8$, we certify $P'_f(t)<0$ throughout $[t_Q,t_R]$. On each interval we bound $a,b,a'$ by their endpoint values in both integrals and bisect if any of the eight derivative bounds has a nonnegative upper endpoint. All eight bounds are negative on each of the 48 resulting intervals. For the remaining signs we evaluate the bounds at the specified projections. We use MPFR 4.2.1 with directed rounding at 112 bits and evaluate both Gaussian tails directly by the complementary error function. At each node we convolve binomial masses and sum over admissible counts. For a small group with probability interval $[p_-,p_+]$, we enclose the mass at $k$ in $\binom nk[p_-,p_+]^k[1-p_+,1-p_-]^{n-k}$. For the background we start at $(1-p)^N$ with recurrence multiplier $(N-k+1)p/(k(1-p))$. Cumulative sums of integrated rank masses cover all list lengths. For both inputs at all three tabulated budgets, summing~\eqref{eq:oracletails} over $k$ gives $f$ times~\eqref{eq:rankmass}. At 144 bits with $L=80$ all signs and displayed values agree.
\end{proof}

\section{Choosing a Weight Without Pool Labels}\label{app:budgetrule}
Theorem~\ref{thm:two} compares mixtures at population cutoffs. For a unit direction of projection $t$ on the arc, let $s_\alpha(t)$ be the score needed to enter the top fraction $\alpha$ of the population. In the three-group model the target scores have mean $a(t)$ and unit variance. Thus
\[
 P_\alpha(t)=\frac{\pi_T}{\alpha}\Phi\big(a(t)-s_\alpha(t)\big).
\]
Maximizing precision amounts to maximizing the target mean minus the cutoff. Subtracting the observed cutoff $s_f(v)$ from both the estimated and true target means leaves the estimation error unchanged. For every unit $v\in S$ its magnitude is at most $\|\widehat\theta_S-\Pi_S\theta\|$. Maximizing the estimated margin costs at most twice this uniform error in true margin, hence at most $2\sqrt{3/n}$ in expectation by Lemma~\ref{lem:inplane}. We next bound the loss in realized precision.

\para{An observable cutoff.}
Let $\theta=\Delta u_\star$ and $S=\operatorname{span}(u,X)$. Fix $1\le f<M$. For a unit vector $v\in S$, let $s_f(v)$ be the $f$th largest score in the observed pool $U=(y_1,\ldots,y_M)$. For a fresh target vector $y_{\rm new}\sim\mathcal N(\theta,I_d)$ independent of the sample, source and pool, the conditional probability of clearing this cutoff is
\[
 \Prb\{v^\top y_{\rm new}>s_f(v)\mid X,u,U\}=\Phi(v^\top\theta-s_f(v)).
\]
All scores use the same centered coordinates. Only the first term inside $\Phi$ needs estimation. Let $\widehat\theta_S=\widehat b/\sqrt n$ with $\widehat b$ from~\eqref{eq:shrink}, retaining its length. For a nonempty compact menu $\mathcal V$ of unit directions in $S$, fixed given $X,u$, choose a measurable maximizer
\begin{equation}
 \widehat v_f\in\arg\max_{v\in\mathcal V}
       \big\{v^\top\widehat\theta_S-s_f(v)\big\}.
 \label{eq:cutoff}
\end{equation}
For instance, the menu can contain the directions along the arc from the sample to the source oriented by the sample. The cutoff is continuous as an order statistic of continuous functions. The rule needs neither the number of targets nor their labels. A full search over the menu requires computing cutoffs for multiple directions.

\begin{proposition}[Choosing with the observed pool]\label{prop:observed}
\looseness=-1 Assume the sample model of Section~\ref{sec:setup} with $d\ge4$ and one fixed source. Conditional on the sample and source, the $h\ge1$ target records in the pool are independent $\mathcal N(\theta,I_d)$ draws. The other records may be arbitrary. Write $\operatorname{Prec}_f(v)$ for the realized precision with any fixed tie rule. For an absolute constant $C$,
\[
 \E\!\left[\sup_{v\in\mathcal V}\operatorname{Prec}_f(v)
                  -\operatorname{Prec}_f(\widehat v_f)\right]
 \le \frac{2h}{f}\left(\sqrt{\frac{3}{2\pi n}}+\frac{C}{\sqrt h}\right).
\]
\end{proposition}

\begin{proof}
Conditional on $X,u$, let $D_h$ be the supremum of the absolute differences between empirical and population probabilities on the projected targets for all open and closed halfplanes of $S$. The fraction of all $h$ targets that enter the list, $(f/h)\operatorname{Prec}_f(v)$, lies between the empirical fractions strictly above and at or above $s_f(v)$. The corresponding population fractions coincide. This argument holds simultaneously for all directions and all cutoffs, including ones chosen after seeing the pool. Consequently
\[
 \sup_{v\in\mathcal V}
 \left|\frac f h\operatorname{Prec}_f(v)-\Phi(v^\top\widehat\theta_S-s_f(v))\right|
 \le D_h+\frac{\|\widehat\theta_S-\Pi_S\theta\|}{\sqrt{2\pi}} .
\]
To bound $D_h$, recall that conditional on $X,u$ the plane is fixed before the target records are drawn. Halfplanes in this plane have VC dimension three. Halfplanes with rational coefficients suffice for the supremum. For each open or closed halfplane, shift the boundary slightly inward or outward, respectively, then approximate the coefficients by rationals. The approximations preserve membership on the finite sample and their probabilities converge because the projected Gaussian puts zero mass on lines. The VC maximal inequality for this countable class gives $\E[D_h\mid X,u]\le C/\sqrt h$ \citep[Lemma~3]{aistleitner2015fully}.

By Lemma~\ref{lem:inplane}, $\E\|\widehat\theta_S-\Pi_S\theta\|^2\le3/n$. Since~\eqref{eq:cutoff} maximizes the displayed surrogate probability, its loss is at most twice the uniform error in units of recall. Multiplication by $h/f$ proves the claim.
\end{proof}

The estimate is dimension free because the plane was fixed before seeing the targets. Estimating the centering vector from those same targets can change the plane. A summary derived from those records can also break the conditional sampling assumption. The bound can exceed one for short lists or few examples.

\subsection{Consistency of the observed cutoff}\label{app:consistent}

\begin{corollary}[Choosing from unlabeled scores]\label{cor:consistent}
In the independent three-group Gaussian model with known background, fix $0<c<1$ and $\Delta,B>0$. Let $d,M\to\infty$ with $\kappa/d\to x_0\in(0,\infty)$, positive limiting group proportions and $f/M\to\alpha\in(0,1)$. With the full arc as the menu, the realized precision of~\eqref{eq:cutoff} converges in probability and in mean to the best population precision on the arc. Its expected gap to the best mixture chosen with the pool labels tends to zero.
\end{corollary}

\begin{proof}[Proof of Corollary~\ref{cor:consistent}]
We prove the result also for grids on the arc with vanishing maximum spacing, including the endpoints in the mesh calculation. If the optimum is unique we also obtain convergence in probability of the selected projection. These claims hold for any $B>0$. The strict conflict assumption in Theorem~\ref{thm:two} is needed for the two distinct thresholds.

Write $q_d=u^\top X/\|X\|$ on the event of correct orientation. Parameterize the random arc by $t_d(w)=q_d+(1-q_d)w$, $0\le w\le1$. With probability tending to one the sign is correct. The coordinate limits in Appendix~\ref{app:twoproof} and uniform continuity of the square root imply that both the true and estimated target mean scores converge uniformly in $w$ to $a(t_Q+(1-t_Q)w)$. The same conclusion holds for the true competitor shift with $b$ replacing $a$.

Conditionally on the sample and source, the centered two-dimensional noises in the basis $(u,e)$ have the same standard Gaussian law in each group. Applying the halfplane bound in the proof of Proposition~\ref{prop:observed} to each group gives uniform convergence in probability over all directions and thresholds for both open and closed halfplanes, since all three group sizes diverge.

Consequently the empirical survival curves converge uniformly to the mixtures in~\eqref{eq:poolmass}, translated by the target means. Since $\alpha$ is interior, the limiting cutoffs lie in a fixed compact interval. The mixture densities have a common positive lower bound on an enlargement of that interval. Inverting gives uniform convergence of the empirical cutoffs. Even if the selected direction creates ties, realized target counts lie between the counts strictly above and at or above the cutoff. Both fractions have the same uniform limit. Thus realized precision and the criterion in~\eqref{eq:cutoff} converge uniformly to $P_\alpha(t)$ and $-z_\alpha(t)$, respectively.

The limiting objectives have identical maximizers because $P_\alpha(t)=(\pi_T/\alpha)\Phi(-z_\alpha(t))$. Compactness and continuity give convergence of the attained precision, also on a grid of vanishing mesh. Uniform convergence covers selection by the realized labels as well. Boundedness yields convergence in mean. For a unique optimum every closed set excluding a neighborhood of it has a strict objective gap, giving convergence of the projection.
\end{proof}

\para{Using the rule with estimated noise.}
The guarantee assumes a known background and Gaussian target scores with a common variance across unit directions. If the variance depends on the direction, equal margins above the cutoff can correspond to different tail probabilities. Appendix~\ref{app:eegmodel} compares the rule with weights fitted on a labeled pilot.

\section{Estimating Noise and Background in Practice}\label{app:rw}
Rule~\eqref{eq:shrink} uses $d-3$ to discount noise in the $d-1$ coordinates perpendicular to the source. In CLIP we estimate the noise from the sample covariance trace (Appendix~\ref{app:clip}). For EEG we estimate the residual variance on calibration blocks (Appendix~\ref{app:eeg}). When both inputs use the same estimated background, as in the text experiments, their inner product also needs a correction.

\para{Known background.}
With $\bar x_\perp=\bar x-(u^\top\bar x)u$, the estimate in the original units is
\begin{equation}
 \widehat w=(u^\top\bar x)u+
 \left(1-\frac{a_0}{n\|\bar x_\perp\|^2}\right)_+\bar x_\perp.
 \label{eq:rule}
\end{equation}
The residual contributes zero when it vanishes. Rule~\eqref{eq:shrink} sets $a_0=d-3$. The trace of the noise covariance gives $a_0=d$ in this model. We can also use its sample estimate $t_x$, the trace of the unbiased sample covariance.

\begin{corollary}[Estimating noise with one fixed source]\label{cor:rwrun}
Let $d\ge4$ and $n\ge2$ in Section~\ref{sec:setup}. With known background, set $a_0=d$ or $a_0=t_x$. For the corresponding choices put
\[
 D_0=3+\frac9{d-3}\quad\text{or}\quad D_0=3+\frac{9+2d/(n-1)}{d-3}.
\]
Then $n\E\|\widehat w-\Pi_S\theta\|^2\le D_0$. The best direction in $S$ exceeds the direction of $\widehat w$ in mean alignment by at most
\[
 \min\left\{2,\frac{2\sqrt{D_0}}{\sqrt\kappa},\frac{2D_0}{|c|\kappa}\right\},
\]
with the last term omitted at $c=0$.
\end{corollary}
\begin{proof}
The Gaussian scatter is independent of $X$ and $(n-1)t_x$ has the $\chi^2_{d(n-1)}$ law. Conditioning on $a_0$ and applying Lemma~\ref{lem:inplane} gives an error bound $3+\E(a_0-(d-3))^2/(d-3)$ in the units of $X$. For $t_x$, the squared bias is nine and the variance is $2d/(n-1)$. The proof of~\eqref{eq:planeupper} now applies with $D_0$ in place of three. Both choices have $D_0\le20$.
\end{proof}

\para{Estimated background.}
Let $\bar b$ be the mean of $n_b$ background records and $\bar A$ the mean of the source records. Write $D=\bar x-\bar b$ and $w=\bar A-\bar b$. Subtracting the same mean introduces a common error. With $t_b$ the background covariance trace, we correct the inner product and squared length of the centered sample mean by
\[
 \hat\Gamma=D^\top w-t_b/n_b,\qquad
 \widehat{\Delta^2}=\|D\|^2-t_x/n-t_b/n_b.
\]
Set $\varepsilon=\operatorname{sgn}(\hat\Gamma)$, choosing $+1$ at zero. The vector $D_\lambda=(1-\lambda)D+\lambda\varepsilon w$ mixes the two inputs at their observed lengths. Figures~\ref{fig:thresholds} and~\ref{fig:context} use unit inputs, which trace the same arc on a different weight scale. The estimated mean target score is
\begin{equation*}\tag{R1}
 \hat g(\lambda)=\frac{(1-\lambda)\widehat{\Delta^2}+\lambda|\hat\Gamma|}{\|D_\lambda\|}.
\end{equation*}
For independent samples of target and background records, a fixed source and a sign chosen in advance, the numerator with $\varepsilon\hat\Gamma$ in place of $|\hat\Gamma|$ is unbiased for $\delta^\top\E D_\lambda$, where $\delta$ is the target shift from the population background. Algorithm~\ref{alg:rw} estimates the sign and floors denominators at $10^{-12}$.

\begin{algorithm}[ht]
\caption{Choosing a source weight for alignment with a shared background}\label{alg:rw}
\begin{algorithmic}[1]
\REQUIRE Sample $x_1,\dots,x_n$, pool $U$, budget $f$, source mean $\bar A$, background statistics $\bar b,t_b,n_b$.
\STATE Compute $D,w$ and the trace $t_x$ of the sample covariance.
\STATE Compute $\hat\Gamma,\widehat{\Delta^2}$ and $\varepsilon$ as above.
\STATE Choose the smallest $\hat\lambda$ maximizing (R1) on $\{0,1/200,\ldots,1\}$.
\STATE Return the $f$ records in $U$ with largest projections on $D_{\hat\lambda}$.
\end{algorithmic}
\end{algorithm}

\para{Why the continuous rule reduces to shrinkage.}
For linearly independent $D,w$ there is a unique $m$ in their plane satisfying $D^\top m=\widehat{\Delta^2}$ and $w^\top m=\hat\Gamma$. Then $\hat g(\lambda)=D_\lambda^\top m/\|D_\lambda\|$. When $m\ne0$, the maximizing direction is the point on the arc closest in angle to $m$. At $m=0$ all weights tie.

With known background zero and no background correction, $D=\bar x$, $w=\|w\|u$, $\varepsilon=\operatorname{sgn}(T)$ and the two equations give $\sqrt n\,m=Tu+(1-t_x/r^2)X_\perp$. For $r^2>t_x$ this is a nonnegative combination of $X$ and $\varepsilon u$. For $r^2\le t_x$ its residual coordinate is nonpositive and the nearest direction is $\varepsilon u$ almost surely. Thus the continuous optimum is the direction in~\eqref{eq:rule} with $a_0=t_x$. Corollary~\ref{cor:rwrun} applies to that continuous choice with known background.

\subsection{Which Estimation Guarantees Survive Beyond Gaussian Samples?}\label{app:robust}
A version of~\eqref{eq:planerisk} survives if we estimate the residual noise energy from the projected sample. Let $x_i$ be i.i.d.\ with mean $\theta$ and covariance $\Sigma$, $n\ge2$. For fixed unit $u$, write $P_\perp=I-uu^\top$, $V=P_\perp\bar x$, $\Sigma_\perp=P_\perp\Sigma P_\perp$, and put
\[
 \hat a=\frac{\sum_i\|P_\perp x_i-V\|^2}{n(n-1)},\qquad
 \tilde\theta_S=(u^\top\bar x)u+(1-\hat a/\|V\|^2)_+V .
\]
A zero $V$ contributes zero. Use the operator norm for covariance matrices.

\begin{proposition}[Projected scatter]\label{prop:robust}
For $S=\operatorname{span}(u,\bar x)$,
\[
 \E\|\tilde\theta_S-\Pi_S\theta\|^2\le
 \frac{u^\top\Sigma u+C\|\Sigma_\perp\|}{n}.
\]
If the projected noise $z=P_\perp(x_i-\theta)$ is symmetric about zero, take $C=80$. With four moments and $\Sigma_\perp\ne0$, one can take $C=60+2C_4/n$ where $C_4=\Var(\|z\|^2)/\operatorname{tr}(\Sigma_\perp^2)$.
\end{proposition}
\begin{proof}
The component along $u$ has mean squared error $u^\top\Sigma u/n$. The other component is exact for $\Sigma_\perp=0$. Otherwise write $g=P_\perp\theta$, $z_i=P_\perp(x_i-\theta)$, $e=V-g$, $L=\|\Sigma_\perp\|$, $N=\|e\|^2+\|g\|^2$, $W=\|V\|^2$, $Q_0=\sum_i\|z_i\|^2$, $P_0=\sum_{i\ne j}z_i^\top z_j$ and $P'=P_0/(n(n-1))$. Then $\hat a-\|e\|^2=-P'$. For $W>0$ the squared error in direction $V/\sqrt W$ is
\[
 \Xi=\frac{\min\{\|g\|^2+e^\top g,-P'-e^\top g\}^2}{W}.
\]
It is at most $N$, since the residual estimate lies between zero and $V$. Set $\Xi=0$ at $W=0$ and read zero over zero as zero. When $|e^\top g|\le N/4$, $W\ge N/2$ and the numerator is at most $3(e^\top g)^2+2(P')^2$ by bounding the negative part of the first argument. Otherwise $N<16(e^\top g)^2/N$. Thus
\[
 \Xi\le16(e^\top g)^2/N+\min\{N,4(P')^2/N\}.
\]
The expectation of the first term is at most $16L/n$ by projecting $e$ along $g$.

For symmetric noise, $N\ge Q_0/n^2-|P'|$. Splitting at $|P'|=Q_0/(2n^2)$ and using $\min\{N,4(P')^2/N\}\le2|P'|$ on the upper side bounds the second term by $8P_0^2/((n-1)^2Q_0)$. Averaging over independent sign flips of the $z_i$ leaves only equal unordered pairs in the square. More explicitly, by symmetry and $Q_0\ge\sum_{k\ne j}\|z_k\|^2$,
\[
 \E\frac{P_0^2}{Q_0}
 =2\sum_j\sum_{i\ne j}\E\frac{(z_i^\top z_j)^2}{Q_0}
 \le 2L\sum_j \E\frac{\sum_{i\ne j}\|z_i\|^2}{\sum_{k\ne j}\|z_k\|^2}\le2nL,
\]
where we integrated over $z_j$ after lowering the denominator. This gives $16nL/(n-1)^2\le64L/n$ for the second term.

With four moments put $a=\operatorname{tr}\Sigma_\perp/n$. On $\{\|e\|^2\ge a/2\}$ the second term is at most $8(P')^2/a$, and elsewhere at most $2|P'|$. Chebyshev and Cauchy--Schwarz bound its expectation by
\[
 \frac{8\Var(P')+4\sqrt{\Var(P')\Var(\|e\|^2)}}{a}
 \le\frac{10\Var(P')+2\Var(\|e\|^2)}{a}.
\]
Independence gives $\Var(P')=2\operatorname{tr}(\Sigma_\perp^2)/(n(n-1))\le4La/n$ and $\operatorname{Cov}(Q_0,P_0)=0$. Thus $\Var(\|e\|^2)\le(C_4/n+2)La/n$ by $\|e\|^2=(Q_0+P_0)/n^2$. Adding the two terms proves the claim.
\end{proof}
The same bound controls the expected squared error in the mean score uniformly over unit directions in $S$, by Cauchy--Schwarz. The results on precision in Appendices~\ref{app:plane} and~\ref{app:equiv} use the Gaussian score law in the pool.

\section{When Does a Class Name Help in CLIP?}\label{app:clip}
The same combination faces two oracles. The oracle selector chooses the input closer to the reference direction. The list oracle chooses the list with more targets.

\subsection{How many images match the name?}\label{app:clipalign}
At the crossover, or tie, images alone match the name in mean alignment. The observed ties range from 1.52 images on Flowers102 to 60.71 on EuroSAT (Figure~\ref{fig:overview}b). The model predicts all four within about $5\%$, with a slight overestimate in each case (Table~\ref{tab:clip}).
\begin{table}[htbp]
\centering\small
\caption{\textbf{How many images match a name or a combination?} We report the crossover in images and evaluate $N_A(n)$ at the tested size $n\ge2$ nearest the predicted crossover on the log scale. The last column gives the mean alignment gain over the oracle selector at $n$ with a pointwise 95\% interval from 2,000 paired resamples of classes.}\label{tab:clip}
\begin{tabular}{@{}lrr rr r rr l@{}}
\toprule
& & & \multicolumn{2}{c}{Crossover} & & \multicolumn{2}{c}{$N_A(n)$} & \\
\cmidrule(lr){4-5}\cmidrule(lr){7-8}
Dataset & Classes & Draws & Model & Data & $n$ & Model & Data & Gain $\uparrow$ [95\% interval]\\
\midrule
Flowers102 & 102 & 20 & 1.56 & 1.52 & 2 & 3.65 & 3.27 & $0.0302\ [0.0247,0.0352]$\\
DTD & 47 & 42 & 10.91 & 10.39 & 8 & 19.48 & 17.83 & $0.0577\ [0.0495,0.0649]$\\
Pets & 37 & 54 & 15.92 & 15.39 & 16 & 32.21 & 31.21 & $0.0886\ [0.0835,0.0932]$\\
EuroSAT & 10 & 100 & 61.58 & 60.71 & 64 & 138.04 & 136.75 & $0.0596\ [0.0439,0.0749]$\\
\bottomrule
\end{tabular}
\end{table}

\para{Inputs.}
We used CIFAR-100 \citep{krizhevsky2009learning} to design the study and evaluated on five other datasets. Figure~\ref{fig:overview}b shows the four with predicted ties within the range of sample sizes tested on Pets (1 to 64 images). They cover flower species in Flowers102 \citep{Nilsback_2008}, texture attributes in the Describable Textures Dataset (DTD) \citep{Cimpoi_2014}, cat and dog breeds in Oxford-IIIT Pets \citep{Parkhi_2012}, and land use and land cover in EuroSAT \citep{Helber_2019}. On the fifth dataset, CIFAR-10, the predicted and observed ties were 310.3 and 317.6 images. On CIFAR-100 they were 8.57 and 8.50. We use the frozen CLIP ViT-L/14 encoders, the standard 224-pixel center crop and the published class names and prompt templates \citep{pmlr-v139-radford21a}. We average the unit text embeddings across templates and normalize the result for each class.

\para{Common coordinates.}
We use all unlabeled images of a dataset to estimate the background mean and the Ledoit--Wolf covariance $C$ \citep{ledoit2004well}. We center the unit image embeddings and whiten them with $C^{-1/2}$. For each class we subtract the mean text vector across classes, multiply by $C^{1/2}$ and normalize. The opposite powers preserve the image--text score up to centering and a class-specific factor. This source uses no labeled image examples.

\para{Reference, sample and pool.}
Labeled reference images determine the forecast and the measurement of alignment. The query uses only the sample, source and common background statistics. We randomly permute the $N$ images of each class, reserve $\min(100,\lfloor N/4\rfloor)$ for ranking and use a third of the remainder rounded down for the reference. We fix the predictions for each split before sampling without replacement from the rest. Calibration informed the size ranges. Sample sizes double from 1 to 16 on Flowers102, 1 to 32 on DTD with an additional size of 48, 1 to 64 on Pets, and 4 to 512 on EuroSAT.

\para{Prediction.}
For class $k$, let $N_{{\rm ref},k}$ be the number of reference images and let $M_k$ and $S_k$ be their mean and covariance in whitened coordinates. Set $r_k^2=\|M_k\|^2-\operatorname{tr}(S_k)/N_{{\rm ref},k}$. All 196 classes in Table~\ref{tab:clip} have $r_k^2>0$. A unit direction $v$ has measured alignment $v^\top M_k/r_k$. We use the source's measured alignment for $c$ and set $\kappa/d=nr_k^2/\operatorname{tr}(S_k)$. For pooled within-class covariance $S$ with $\nu$ residual degrees of freedom, we use the nearest integer to
\[
 d_{\rm eff}=\frac{(1+1/\nu)(\operatorname{tr}S)^2}
 {\operatorname{tr}(S^2)-(\operatorname{tr}S)^2/\nu}.
\]
In table order the rounded dimensions are 588, 658, 635 and 698. We average 400 Gaussian draws per class and size, using the sample covariance trace for the noise in the simulated sample mean. The model curves average classes equally.

\para{Evaluation.}
For images, the source is the transformed text direction $u$. With $D$ the centered image mean and $\varepsilon=\operatorname{sgn}(D^\top u)$, we mix the two unit vectors $D/\|D\|$ and $\varepsilon u$. In (R1) the two numerator coefficients become $\widehat{\Delta^2}/\|D\|$ and $|D^\top u|$. The first accounts for noise in the sample and background means. The second uses the raw inner product because the text direction is centered on the mean text vector. We use the same weight grid as in Algorithm~\ref{alg:rw}. We average over draws within class, then over classes. The oracle selector takes the larger of the sample alignment and the absolute name alignment on each draw. On Pets, the gain over this selector peaks at 16 photos ($0.091$ predicted, $0.089$ observed).

We interpolate image alignment linearly in $\log_2 n$. Matching the name gives the crossover and matching the combination gives $N_A(n)$. On Pets, photos alone reach $0.628$ at 16 and $0.753$ at 32, bracketing the $0.749$ we obtain with 16 photos and the name (Figure~\ref{fig:overview}a).

\subsection{When does the combination beat the better list?}\label{app:cliplists}
For each class $k$, let $f_k$ be its number of images in the pool. Each of the three directions ranks the same images and returns $f_k$ of them. The count sets the budget and never enters the scores. On every draw the list oracle takes the better of the lists from the sample and the class name. In particular, we take the maximum \emph{before} averaging over draws within a class. We then average classes equally.

\begin{table}[!htb]
\centering\small
\caption{\textbf{A combination that beats both inputs on average can still lose to the list oracle.}
Precision (\%) at the same sample sizes as Table~\ref{tab:clip}. The last column gives the paired difference in percentage points with a pointwise 95\% interval from 2,000 bootstrap resamples of classes.}\label{tab:cliplists}
\setlength{\tabcolsep}{4pt}
\begin{tabular}{@{}lrrrrrl@{}}
\toprule
Dataset & $n$ & Images $\uparrow$ & Name $\uparrow$ & Combined $\uparrow$ & List oracle $\uparrow$ & Combined $-$ oracle $\uparrow$\\
\midrule
Flowers102 & 2 & 68.35 & 73.66 & 83.39 & 85.25 & $-1.86\ [-2.90,-0.86]$\\
DTD & 8 & 51.55 & 52.84 & 63.28 & 60.24 & $+3.04\ [+2.23,+3.86]$\\
Pets & 16 & 77.31 & 83.92 & 87.75 & 86.73 & $+1.02\ [-0.26,+2.38]$\\
EuroSAT & 64 & 69.57 & 62.70 & 81.31 & 76.42 & $+4.89\ [+2.74,+7.06]$\\
\bottomrule
\end{tabular}
\end{table}

\begin{samepage}\para{The value of seeing the labels.}
On Flowers102 the combination gains 9.73 percentage points over the stronger input in mean precision. The list oracle can use the name on one draw and the images on the next. This flexibility puts it 1.86 points ahead of the combination. On DTD and EuroSAT, even this choice leaves useful information in the discarded input.\par\end{samepage}

\para{Changing the number of examples.}
We chose the size nearest the predicted tie before scoring the lists. At the smallest tested size for combining, the list oracle leads on all four datasets. The combination takes the lead at intermediate sizes and the gap narrows again as the sample grows (Table~\ref{tab:clipsizes}).

\begin{table}[!htb]
\centering\small
\caption{\textbf{The advantage over selecting a list varies with sample size.} Mean precision of the combination minus that of the list oracle, in percentage points, at the same class-specific budgets throughout. Bold entries mark the comparisons in Table~\ref{tab:cliplists}. Dots denote untested sizes.}\label{tab:clipsizes}
\setlength{\tabcolsep}{4pt}
\begin{tabular}{@{}lrrrrrrrrrr@{}}
\toprule
& \multicolumn{10}{c}{Precision gain $\uparrow$ by number of images $n$}\\
\cmidrule(l){2-11}
Dataset & 2 & 4 & 8 & 16 & 32 & 48 & 64 & 128 & 256 & 512\\
\midrule
Flowers102 & $\mathbf{-1.86}$ & $+0.94$ & $+0.58$ & $+0.14$ & $\cdot$ & $\cdot$ & $\cdot$ & $\cdot$ & $\cdot$ & $\cdot$\\
DTD & $-2.04$ & $+0.57$ & $\mathbf{+3.04}$ & $+3.31$ & $+1.60$ & $+0.88$ & $\cdot$ & $\cdot$ & $\cdot$ & $\cdot$\\
Pets & $-4.96$ & $-2.08$ & $-0.17$ & $\mathbf{+1.02}$ & $+0.74$ & $\cdot$ & $-0.04$ & $\cdot$ & $\cdot$ & $\cdot$\\
EuroSAT & $\cdot$ & $-1.45$ & $+1.62$ & $+4.09$ & $+6.23$ & $\cdot$ & $\mathbf{+4.89}$ & $+2.90$ & $+1.36$ & $+0.31$\\
\bottomrule
\end{tabular}
\end{table}

\para{Matching retrieval precision.}
For each dataset in Figure~\ref{fig:overview}c, we interpolate mean precision for images alone linearly in $\log_2 n$. At the sample sizes in Table~\ref{tab:clip}, the combinations match 4.22 images on Flowers102, 16.17 on DTD, 31.92 on Pets and 130.83 on EuroSAT. On Pets, for example, 16 photos and the name reach $0.87751$ in mean precision. Photos alone give $0.77307$ at 16 and $0.87790$ at 32.

\section{Retrieving One of Two Rare Categories from EEG}\label{app:eeg}

\subsection{What information is available at ranking time?}\label{app:eegsetup}
Participants monitored both rare categories, but the analyst wants images of just one. The detector uses the distinction between rare and background frames. The example labels identify which of the two categories to retrieve. We average over both choices of target. Section~\ref{sec:eeg} uses EEG alone from the NeuBCI multi-class target detection dataset \citep{Li_2025}, version V2, \url{https://doi.org/10.57760/sciencedb.17705}. The original study combines EEG and eye movements for classification.

\begin{table}[htbp]
\centering
\caption{\textbf{EEG study design and use of labels.} Both rules rank the same frames. The detector and examples come from the participant being evaluated. The model that predicts a weight for each list length uses a separate pilot group.}\label{tab:eegdesign}
\small
\begin{tabular}{@{}>{\raggedright\arraybackslash}p{.205\linewidth}@{\hspace{.026\linewidth}}>{\raggedright\arraybackslash}p{.76\linewidth}@{}}
\toprule
\textbf{Stage} & \textbf{Information available and how we use it} \\
\midrule
Participants & A deterministic hash of participant ID assigns 15 of 43 participants to the pilot. We fixed the design, primary comparisons, forecast parameters and pilot weights before evaluating the remaining 28.\\
\addlinespace
Recording blocks & Consecutive one-second EEG epochs overlap by 900 ms. Within each task, two blocks train the detector, two supply $n$ labeled examples and one supplies the pool. We use all five cyclic rotations of these roles.\\
\addlinespace
Pool & A block contains about 1,000 frames, including about 30 targets and 30 competitors. List length $f$ counts frames regardless of pool size. We rank by the inner product of the query with each frame's EEG features.\\
\midrule
Shrinkage & Each query gets one detector weight for all list lengths. We estimate residual noise from the four blocks used for the detector and examples.\\
\addlinespace
Pilot model & For each $(n,f)$ we compare 41 weights from 0 to 1 in steps of 0.025. Scores for labeled targets, competitors and background in the pilot predict which weight retrieves the most targets (Appendix~\ref{app:eegmodel}).\\
\addlinespace
Evaluation labels & Pool labels determine precision, the better input list on each draw for the list oracle, and the best weight in Figure~\ref{fig:eeg}c. Neither shrinkage nor the pilot model uses these labels to set its weight.\\
Pool controls & We remove the competing category or an equal number of uniformly sampled background frames. The query and scores of all remaining frames stay fixed.\\
\midrule
Averaging & We average 40 draws for each of five block rotations, three tasks and both target choices, then weight participants equally. Different list lengths use prefixes of the same ranking for each fixed query.\\
\addlinespace
Uncertainty & We resample participants, keeping all methods and trials for each participant together. We use 2,000 bootstrap resamples for pointwise $95\%$ percentile intervals. For each resample we recompute both crossings before taking their difference.\\
\bottomrule
\end{tabular}
\end{table}

\para{Representation.}
We use the supplied one-second, 64-channel epochs and omit channels whose standard deviation exceeds $100\,\mu\mathrm V$ in any block. We estimate eight spatial filters on the participant's other two tasks, using the distinction between rare and background frames. Using a variant of the spatial filters of \citet{Rivet_2009}, we whiten the second moment across channels and take the leading eigenvectors of $HH^\top$, where $H$ is the difference of the whitened group mean waveforms (channels by time). We average each filtered waveform in ten consecutive 100 ms windows. A Ledoit--Wolf covariance estimate \citep{ledoit2004well} from the four non-pool blocks whitens the resulting $d=80$ features. We center each block on its unlabeled mean. Subtracting the same vector from every candidate has no effect on its rank.

\para{Directions.}
Let $u$ be the unit direction of the difference between the mean rare and mean background responses in the detector blocks. From the $N$ frames in the two sample blocks combined, we draw $n$ distinct examples of the desired category. Let $D$ be their mean minus the mean of the other $N-n$ frames in these blocks, including any unselected rare frames. Set $Q=D/\|D\|$ and orient the detector as $u'=u\,\operatorname{sgn}(D^\top u)$, with a positive sign at zero. We compare the two endpoints, unit-normalized mixtures of $(1-\lambda)Q+\lambda u'$ on the grid $\{0,0.025,\ldots,1\}$, and shrinkage. 

{\clubpenalty=10000
\para{Noise estimate and sensitivity.}
For $r_D^2=\|D-(D^\top u)u\|^2$, $\nu=1/n+1/(N-n)$ and mean within-block variance $\hat\sigma^2$ per whitened coordinate in the two detector blocks and two sample blocks, the shrinkage factor on the residual is
\[
 \left(1-\frac{(d-1)\hat\sigma^2\nu}{r_D^2}\right)_+.
\]
The numerator $(d-1)\hat\sigma^2\nu$ estimates the noise energy in the $d-1$ residual coordinates. Using $d-3$ as in~\eqref{eq:shrink}, with the same estimated variance, examples and pools, moves the shrinkage crossing by at most one place across all eight sample sizes. At $n=16$ the mean detector weight falls from $0.80$ to $0.78$. The change in precision relative to the sample remains negative at five places ($-6.5$ percentage points) and positive at 50 ($+5.0$). Removing competitors gives a 5.9-point gain at five places.\par}

\subsection{From mean target scores to list precision}\label{app:eegmeas}
Let $m_P$ and $m_Q$ be the differences between the target and background means, using all labeled frames in the pool block and in the sample blocks respectively. These labels enter the measurement after the direction is chosen. For a unit ranking direction $v$ we report the normalized projection
\[
 \widetilde A(v)=
 \frac{\operatorname{avg}(v^\top m_P)}
 {\sqrt{\operatorname{avg}(m_P^\top m_Q)}}.
\]
The averages follow Table~\ref{tab:eegdesign}. Taking the inner product of shifts from distinct blocks avoids squaring a single noisy estimate. With independent errors about a shared shift, this inner product estimates its squared length. Here shifts can vary by block and participant. This ratio measures alignment on a common scale across methods and differs from an average of individual cosines. The bootstrap recomputes the denominator on each draw. At $n=16$ shrinkage improves the ratio over the sample by $0.146$ $[0.142,0.151]$ and over the detector by $0.007$ $[0.006,0.008]$. At $n=2,4,8$ the detector has higher alignment than shrinkage.

\para{Equivalent sample size.}
For each list length we match shrinkage at $n=16$ to the mean precision of the examples alone as in~\eqref{eq:equiv}, interpolating linearly in $\log_2 n$ across the eight sizes in Table~\ref{tab:eegthresholds}. At 5, 10, 20, 30 and 40 places the matches are 6.7, 8.1, 12.2, 18.3 and 29.2 labeled examples of the desired category given the trained detector. At 50 places shrinkage exceeds the highest measured mean, so we do not extrapolate.

\para{Five versus fifty places.}
For shrinkage with 16 examples, we predicted a mean loss at five places and a gain at 50. All 28 participants showed both signs. At five, even eight examples alone beat shrinkage by 2.19 percentage points $[1.26,3.15]$ on average. At 50, shrinkage beats the detector by 0.39 points $[0.30,0.47]$ and 32 examples by 1.40 $[1.13,1.66]$. The difference from 48 examples is $+0.19$ $[-0.02,0.38]$.

\para{Tuning for alignment.} In an exploratory check, we chose one fixed weight per sample size to maximize estimated alignment on 15 pilot participants (grid in Appendix~\ref{app:eegsetup}). At $n=16$ the chosen weight ($0.775$) also maximized it on the 28 held-out participants ($0.955$ versus $0.949$ for shrinkage). For $n\ge8$, shrinkage was within $0.01$ of the grid maximum. Pilot weights matched all eight shrinkage crossings in Table~\ref{tab:eegthresholds} and helped from the first place without competitors.

\para{Competition.}
With 16 examples, increasing the detector weight from zero to $0.75$ raises the target lead over background from 2.97 to 4.07 background standard deviations. It falls to 4.01 with the detector alone. We orient the detector separately for each sample (Appendix~\ref{app:eegsetup}). Averaged over both target choices, the lead over competitors is 0.27 at weight zero and 0.00 at weight one. From five to 100 places the increase in the weight maximizing mean precision differs by $0.80$ $[0.63,1.00]$ between the full pool and the pool without competitors. At five places, shrinkage changes precision relative to the sample by $+5.9$ percentage points $[5.0,6.9]$ after removing competitors and by $-6.8$ points $[-7.7,-6.0]$ after removing as many background frames.

\subsection{Predicting weights and crossings on new participants}\label{app:eegmodel}
The EEG score model extends the geometry of Section~\ref{sec:twobudgets}. Competitors have a component orthogonal to the detector and scores have different variances across directions and groups. To specify the forecast, write $m_{C,P},m_{C,Q}$ for the competitor means relative to background in the pool and sample blocks, respectively, and $\perp$ for projection off the detector. Put
\[
 a_T=\operatorname{avg}(u^\top m_P),\qquad a_C=\operatorname{avg}(u^\top m_{C,P}),\qquad
 X_T=\operatorname{avg}(m_{P,\perp}^\top m_{Q,\perp}),\qquad
 X_C=\operatorname{avg}(m_{C,P,\perp}^\top m_{Q,\perp}).
\]
For $X_C$ we average over both choices of which rare category is designated as the target. We estimate $\tau_D=\operatorname{avg}|D^\top u|$ across sizes and approximate $\|D_\perp\|$ by $p_n$ with $p_n^2=b_0+b_1\nu$. We fit this line to the mean squared residuals, weighting the residuals by $1/\nu$ before squaring. We use the pilot mean $N$ in $\nu$. The sample has forecast coordinates proportional to $(\tau_D,p_n)$ in the detector and residual directions. Each mixture combines the unit vector along $(\tau_D,p_n)$ with $(1,0)$ and normalizes the result. For shrinkage we multiply $p_n$ by the estimated shrinkage factor before normalization.

Let $(t,w)$ be the coordinates of a unit query along the detector and residual directions, respectively. The target, competitor and background score means are
\[
 \mu_T=a_Tt+(X_T/p_n)w,\qquad \mu_C=a_Ct+(X_C/p_n)w,\qquad \mu_0=0 .
\]
For each group we use variance $v_\parallel t^2+v_\perp w^2$ with the average variance along the detector and the mean variance per orthogonal coordinate. The two rare categories share variance parameters. At each weight the cutoff $s_f$ satisfies $\sum_j M_j\bar\Phi((s_f-\mu_j)/\sigma_j)=f$, where $j$ indexes the three groups, $M_j$ is the pilot mean count and $\sigma_j$ the modeled standard deviation. The selected weight maximizes predicted precision $M_T\bar\Phi((s_f-\mu_T)/\sigma_T)/f$. The model uses pilot labels for moments and counts. The calculation does not fit the precision curve.

\begin{table}[htbp]
\centering\small
\caption{\textbf{Small weights begin to help earlier.} Each crossing is the first budget from which mean precision exceeds the sample's through 100 places. Observations include paired 95\% intervals. Forecasts use the pilot. The diagnostic recomputes moments using evaluation labels. The gap subtracts the observed weight-0.1 crossing from the shrinkage crossing.}\label{tab:eegthresholds}
\begin{tabular}{@{}r rrr rrr r@{}}
\toprule
&\multicolumn{3}{c}{Weight 0.1}&\multicolumn{3}{c}{Shrinkage}&\\
\cmidrule(lr){2-4}\cmidrule(lr){5-7}
$n$ & Observed & Forecast & Diagnostic & Observed & Forecast & Diagnostic & Gap\\
\midrule
2 & 1 [1,1]&1&1&1 [1,1]&1&1&0 [0,0]\\
4 & 1 [1,1]&1&1&1 [1,2]&3&5&0 [0,1]\\
8 & 1 [1,1]&2&4&13 [10,15]&11&18&12 [9,14]\\
12 & 1 [1,4]&6&9&21 [19,24]&18&25&20 [17,22]\\
16 & 8 [4,9]&10&15&28 [25,30]&23&30&20 [18,22]\\
24 & 18 [14,21]&17&23&35 [32,37]&28&35&17 [15,19]\\
32 & 25 [22,28]&21&28&39 [37,40]&31&38&14 [12,15]\\
48 & 34 [30,37]&27&34&43 [41,44]&35&41&9 [7,11]\\
\bottomrule
\end{tabular}
\end{table}

\para{How early does any tested weight help?}
At $n=2,4$ both rules help from the first place. A single weight's crossing bounds the earliest sustained gain from above. Using evaluation labels, we compare the earliest crossing among the 40 positive fixed weights with the crossing obtained by maximizing mean precision separately at each length. Both comparisons require a gain over the sample through 100 places.

At each of the eight sample sizes, weight $0.1$ starts helping within two places of the earliest fixed-weight crossing. Allowing the weight to vary changes only the result for 48 examples, from 32 places to 31, compared with 34 for weight $0.1$. With 16 examples, weights $0.025$ and $0.05$ both improve mean precision from seven places onward. The largest gain there is just $0.05$ percentage points.

\para{Why does the pilot predict the shrinkage crossing too early?}
With 24, 32 and 48 examples, the pilot predicts that shrinkage will help seven to eight places too early. Of the six forecasts for shrinkage and weight $0.1$ at these sizes, one falls inside the corresponding pointwise interval (Table~\ref{tab:eegthresholds}). The residual terms $X_T$ and $X_C$ are farther apart in the evaluation group. Their values are $(1.12,0.52)$ on the pilot and $(1.19,0.41)$ on the 28 evaluation participants.

To assess how much these differences explain, we recompute both crossings using moments from the evaluation participants. At the three largest sample sizes this diagnostic reduces the mean absolute error for shrinkage from 7.7 places to 1.0. For weight $0.1$ the error falls from 4.0 to 2.7 places at these sizes but rises from 2.5 to 3.2 across all eight. Group differences in these moments account for much of the delay in the shrinkage crossing.

\para{Sensitivity to the representation.}
The reduction in error for shrinkage is similar with 40 and 160 coordinates. With a detector trained on the other two tasks, the corresponding mean absolute error at 80 coordinates remains 6.0 places.

\begin{samepage}\para{Choosing a weight without knowing the exact crossing.}
How much precision do we lose by choosing the weight from the predicted score distributions? Table~\ref{tab:eegloss} compares each choice with a weight tuned on the other 27 evaluation participants for the same sample size and list length.\par\end{samepage}

\begin{table}[htbp]
\centering\small
\caption{\textbf{Loss relative to direct tuning on other evaluation participants.} For each participant and each $(n,f)$ we select the reference weight on the other 27 participants. Loss is the mean paired precision deficit in points within each cell. We report its maximum and mean over eight sample sizes and $f=5,10,20,30,50,100$.}\label{tab:eegloss}
\begin{tabular}{@{}lrr@{}}
\toprule
Method & Largest loss $\downarrow$ & Mean loss $\downarrow$\\
\midrule
Sample & 25.83 & 5.70\\
Detector & 12.45 & 3.82\\
Shrinkage & 7.09 & 2.37\\
Observed cutoff with estimated noise & 4.06 & 1.55\\
One weight per sample size on pilot & 2.18 & 0.75\\
Direct tuning per size and budget on pilot & 0.37 & 0.09\\
Score model on pilot & 0.34 & 0.04\\
\bottomrule
\end{tabular}
\end{table}

\begin{samepage}For each sample size, the best single weight minimizes the largest loss on the pilot relative to tuning separately at each of the six list lengths. Allowing the weight to vary with list length reduces the largest loss on new participants from 2.18 points to 0.37 for direct pilot tuning and 0.34 for the score model. The model's mean advantage over direct tuning is $0.05$ points $[-0.01,0.12]$. The cutoff rule of Appendix~\ref{app:budgetrule} uses the same grid with estimated noise and no pilot labels. Its largest mean loss occurs at 24 examples and five places. At $n=16$ the list oracle still leads the pilot model by 5.9 points at five places and 2.1 at 20 (Table~\ref{tab:eeg}).\par\end{samepage}

\para{When does a smaller weight help?}
The pilot model beats the stronger input in both prespecified tests of this question. It gains 2.9 percentage points $[2.5,3.5]$ with eight examples and ten places. With 16 examples and 20 places, the stronger input is the sample and the gain is 0.9 points $[0.6,1.3]$.

Can a smaller weight beat both inputs when shrinkage loses to the sample? At the prespecified setting of 24 examples and 20 places, shrinkage loses 3.1 points to the sample. The pilot model beats the detector by 5.9 points but gains only 0.1 points over the sample, with an interval that includes zero. In an exploratory joint comparison at 16 examples and the same 20 places, the pilot weight of $0.25$ beats both inputs while shrinkage loses 2.0 points $[1.2,2.7]$ to the sample. The order of the crossings transfers more reliably than their exact locations.

\clearpage
\section{Source Quality and Competition in Text}\label{app:text}
We vary the quality of a blog archive, remove competing records in biographical search and change how we represent the same texts. The first and third comparisons measure alignment. The second measures precision at fixed scores.

\subsection{How many recent posts match an older archive?}\label{app:blogtie}
The target is the direction from the background mean to the mean of a writer's recent posts. How many recent posts match the alignment of 48 earlier posts? When we replace half the archive with posts by other writers, the answer falls from about 24 to about six. The Gaussian model tracks this change with two different text encoders (Table~\ref{tab:blogtie}).

\begin{table}[!htb]
\centering\small
\caption{\textbf{Replacing half the archive cuts its value to about a quarter.} Entries give the number of recent posts whose mean alignment matches that of the oriented archive. At 75\% replacement, the sample leads at every tested size in both the model and the data.}\label{tab:blogtie}
\begin{tabular}{@{}l rr rr@{}}
\toprule
& \multicolumn{2}{c}{MiniLM} & \multicolumn{2}{c}{MPNet}\\
\cmidrule(lr){2-3}\cmidrule(l){4-5}
Posts replaced & Predicted & Observed & Predicted & Observed\\
\midrule
None & 23.8 & 24.5 & 23.6 & 23.0\\
12 of 48 & 15.3 & 15.9 & 15.2 & 14.6\\
24 of 48 & 6.7 & 6.4 & 6.7 & 5.3\\
36 of 48 & \multicolumn{2}{c}{Sample leads} & \multicolumn{2}{c}{Sample leads}\\
\bottomrule
\end{tabular}
\end{table}

\para{What does combining add?}
At 16 recent posts, combining with the intact archive beats the oracle selector in mean alignment for \textbf{49 of 50 writers with each encoder}. The mean gains in alignment are $0.052$ with MiniLM and $0.054$ with MPNet. With both encoders, the selector leads at four posts and the combination leads at every tested size from eight through 64. For example, with MiniLM, Algorithm~\ref{alg:rw} at 16 posts reaches $0.652$, compared with $0.600$ for the selector and $0.623$ for 32 recent posts alone.

\para{How we form the samples.}
We take the 50 most prolific writers in the Blog Authorship Corpus \citep{schler2006effects} after filtering out posts shorter than 20 words. We order dated posts by date, breaking ties by file order. The earliest 30\% form the archive period. We assign each post at random to the reference or evaluation set. Within the evaluation set, we draw the archive from the early period and $n\in\{4,8,16,32,64\}$ posts from the later period. We keep the recent sample fixed across replacement levels and draw replacements from a separate pool of other writers. We average ten draws per size within each writer and weight writers equally.

\para{Measuring alignment.}
We use the sentence encoders all-MiniLM-L6-v2 and all-mpnet-base-v2 \citep{reimers2019sentence,wang2020minilm,song2020mpnet} on the same posts. We mean-pool up to 128 tokens, normalize each embedding and whiten using a Ledoit--Wolf covariance fitted on 20,000 background posts. The weight uses 10,000 separate background posts. Let $\hat r$ be the mean of a writer's $N_{\rm ref}$ recent reference posts relative to the background, and $S$ the pooled within-writer covariance of recent evaluation posts. We measure a unit direction $v$ by $v^\top\hat r/r_0$, where $r_0^2=\|\hat r\|^2-\operatorname{tr}(S)/N_{\rm ref}$. We orient the archive toward the sample for the crossover. The oracle takes the larger of sample alignment and absolute archive alignment on each draw.

\para{Predicting the tie.}
We use the measured archive alignment and $\kappa=n r_0^2\operatorname{tr}(S)/\operatorname{tr}(S^2)$. The effective dimension $(\operatorname{tr}S)^2/\operatorname{tr}(S^2)$ is 348.5 for MiniLM and 647.6 for MPNet. For each sample size we simulate 1,000 Gaussian draws per grid point. We use 41 equally spaced alignments from $-1$ to 1 and 18 logarithmically spaced signals from 10 to 12,000, extending the grid by three steps for MPNet. We interpolate in alignment and log signal for each draw, then average over draws and writers. For both the model and the data we locate the zero of the mean alignment difference by linear interpolation in $\log_2 n$.

\clearpage
\subsection{Which sentences displace the targets?}\label{app:rwkuquality}
We search Wikipedia for sentences about one person. To introduce a known competitor, we replace some of the source biographies with biographies of a second person. If the resulting ranking admits too many sentences about that person, removing those sentences should help more than removing as many unrelated sentences.

\para{What we compare.}
Algorithm~\ref{alg:rw} estimates a weight for alignment from each sample and archive. We compare its precision at 16 places with that of a fixed weight tuned for precision on other people. Here we measure how much of the gap between these two rankings disappears when the competitor leaves the pool. In the EEG control the comparison was with the sample alone.
\begin{table}[!htbp]
\centering\small
\caption{\textbf{Removing the competing person's sentences closes most of the precision gap.} Entries give the precision of Algorithm~\ref{alg:rw} minus that of the tuned weight, in percentage points, averaged over five sample sizes and four nonzero replacement levels. In the last two columns we remove the same number of sentences.}\label{tab:poolquality}
\begin{tabular}{@{}llrrr@{}}
\toprule
Generator & Competitor & Full pool $\uparrow$ & Random removal $\uparrow$ & Competitor removed $\uparrow$ \\
\midrule
LLaMA3 & Uniform & $-2.53$ & $-2.54$ & $-0.61$\\
LLaMA3 & Nearest & $-6.52$ & $-6.53$ & $+0.30$\\
Phi-3 & Uniform & $-2.64$ & $-2.64$ & $-0.60$\\
Phi-3 & Nearest & $-6.91$ & $-6.92$ & $+0.37$\\
\bottomrule
\end{tabular}
\end{table}

\para{How many places does the competitor take?}
For LLaMA3 with a uniformly drawn competitor, two sample sentences and half the archive replaced, the competitor takes 4.51 of 16 places on average under Algorithm~\ref{alg:rw} and 1.00 under the tuned weight.

\para{Samples and candidates.}
RWKU \citep{jin2024rwku} contains Wikipedia passages about 200 people. We retain sentences of six or more words, embed them with MiniLM and split passages by index parity. The reference half supplies the whitening transform and each person's direction. The evaluation half contains 27,597 sentences. We require at least 80 evaluation and 20 reference sentences per target. Of the 134 eligible people, 69 with even indices supply the tuning data and 65 with odd indices supply the evaluation data. For each person and each of ten draws we reserve 64 evaluation sentences and exclude them and their exact copies from the pool. Prefixes of lengths $2,4,8,16,32$ give nested samples from the same person and leave the candidate pool unchanged.

\para{Sources.}
RWKU supplies biographies generated by LLaMA3-8B-Instruct and Phi-3 Mini from a name and a short biographical note, independently of our sentence draws. We draw 48 biographies per archive and replace 12, 24, 36 or all 48 with biographies from the same generator about one other person. We choose that person uniformly among the other 199 or by highest cosine with the target's reference direction. We average sentence vectors within the resulting collection, so longer biographies contribute more sentences.

\para{Tuning and removal.}
For each generator, sample size and competitor selection method we tune one weight over 201 equally spaced values in $[0,1]$. For this fixed weight we rescale each centered archive vector to the generator's mean length over 200 people. Algorithm~\ref{alg:rw} uses the observed length. We maximize mean precision at 16 places over the tuning targets and all five levels including intact archives.

For each archive with replacements we remove either the competitor's non-target sentences or an equal number of random sentences about neither person. We hold the weights fixed and retain the original scores of all remaining sentences in both rankings. We average draws within each target, then weight targets, sizes and replacement levels equally. Intervals are pointwise 95\% percentile intervals from 5,000 paired bootstrap resamples of the 65 evaluation targets.

\para{Which removal closes the gap?}
For LLaMA3 with a uniformly drawn competitor, removing sentences about that person closes 76.1\% $[61.2,95.5]$ of the precision deficit across the five sample sizes and four replacement levels. The improvement over random removal is 1.93 percentage points $[1.63,2.23]$.

For both generators, the deficit is largest when the competitor is the target's nearest neighbor. Removing unrelated sentences leaves this deficit almost unchanged. Removing the same number of sentences about that one competitor eliminates it.
\clearpage
\subsection{How does the tie move when we change text representations?}\label{app:textties}

A source can match different numbers of examples even when we keep its contents and the sample texts fixed. For example, take insults as the target on Jigsaw and form the source from equal numbers of other toxic comments and clean comments about music. The sample matches the source in mean alignment at 3.36 comments with MiniLM and 9.42 with Qwen. The Gaussian model gives 3.26 and 9.44, respectively.

\begin{figure}[ht]
\centering
\includegraphics[width=\textwidth]{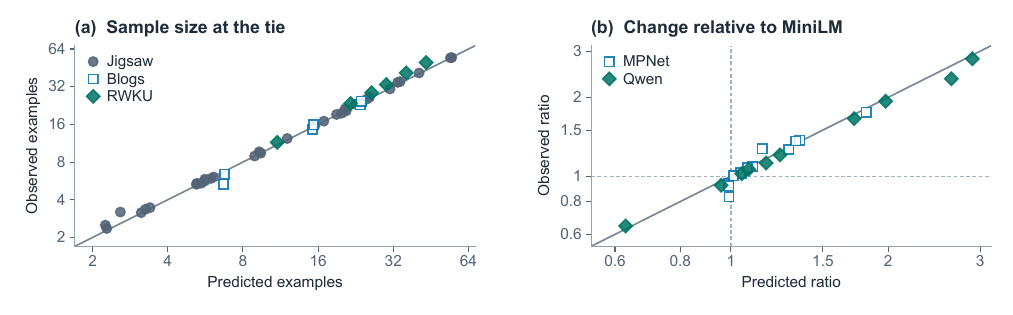}
\caption{\textbf{Changing the representation can shift the tie.} (a) Numbers of examples needed to match the oriented source in mean alignment. Each point represents one of the 44 conditions with both ties in range. (b) Ratios of tie sizes for the same texts represented with MPNet or Qwen instead of MiniLM. Values above one mean that more examples are needed to match the source. The solid diagonals indicate exact agreement.}\label{fig:textties}
\end{figure}

\para{Measuring the tie.}
For the descriptive comparisons in Figure~\ref{fig:textties}, we estimate signal, noise and source alignment separately in each representation. As in Appendix~\ref{app:blogtie}, labeled reference texts determine the target shift, and within-target variation on the evaluation texts determines the noise scale and effective dimension. We average sample and oriented-source alignment at each size, both for the Gaussian model and for the data. We interpolate their difference linearly in $\log n$ to locate the tie. On Jigsaw and RWKU the sample size doubles from 2 to 64. The blogs use the sizes in Appendix~\ref{app:blogtie}.

\para{Comments and posts.}
On Jigsaw \citep{jigsaw2017toxic}, the two targets are comments labeled \emph{insult} or \emph{obscene}. Each of nine sources excludes the target label. We use each of the four other toxicity subtypes, the remaining toxic comments, random clean comments and three variants replacing $25\%$, $50\%$ or $75\%$ of a 2,000-comment toxic source with clean comments about music. We draw both sources and samples from the evaluation half and average over 200 draws per size. We represent the comments with MiniLM, MPNet and token-averaged activations after layer 11 of Qwen3.5-2B-Base \citep{qwen3.5}. This gives 54 conditions. The four archive replacement levels and two encoders in Appendix~\ref{app:blogtie} give eight more.

\para{Generated biographies.}
For alignment we use all 134 eligible people from Appendix~\ref{app:rwkuquality}, with ten samples per person and size. For each of LLaMA3 and Phi-3 Mini we average MiniLM sentence embeddings from 60 biographies per person, with and without subtracting the mean for the other 199 people. Two further sources use one or four LLaMA3 biographies. A seventh uses 60 LLaMA3 biographies of a different person. These comparisons do not use the archive replacements or the tuned weights of the retrieval experiment.

\para{Agreement across conditions.}
Write $n_{\rm obs}$ and $n_{\rm pred}$ for the observed and predicted sample sizes at the tie. Both fall within the tested range in 44 of 69 conditions. Across these 44 conditions the median absolute relative error $|n_{\rm obs}/n_{\rm pred}-1|$ is $2.6\%$ and the maximum is $23.6\%$. All six in-range RWKU ties occur later than predicted, by a median of $10.1\%$. In 22 conditions both ties fall outside the range on the same side. The other three disagree at the lower boundary of two comments.

\para{Paired changes.}
Both predicted ties fall in range for 13 MiniLM--MPNet pairs and 10 MiniLM--Qwen pairs. All 23 also have both observed ties in range. One further MiniLM--MPNet pair has both observed ties in range but a predicted MiniLM tie below two comments. The 23 plotted pairs share 13 MiniLM baselines, ten of which appear twice. Let $r$ denote the tie size in the second representation divided by that in MiniLM. The median $|r_{\rm obs}/r_{\rm pred}-1|$ is $2.7\%$ and the maximum is $15.8\%$. The model captures the direction of all 18 increases and five decreases, including changes as small as $0.5\%$.


\begin{thebibliography}{44}
\providecommand{\natexlab}[1]{#1}
\providecommand{\url}[1]{\texttt{#1}}
\expandafter\ifx\csname urlstyle\endcsname\relax
  \providecommand{\doi}[1]{doi: #1}\else
  \providecommand{\doi}{doi: \begingroup \urlstyle{rm}\Url}\fi

\bibitem[Aimoldin et~al.(2026)Aimoldin, Mussabayeva, Chen, and
  Liu]{aimoldin2026source}
Aimoldin, A., Mussabayeva, A., Chen, Y., and Liu, X.
\newblock {Source Alignment or Signal Strength? The Value of Side Information
  in Direction Estimation}.
\newblock Preprint, 2026.

\bibitem[Aistleitner(2015)]{aistleitner2015fully}
Aistleitner, C.
\newblock Fully explicit large deviation inequalities for empirical processes
  with applications to information-based complexity.
\newblock \href{https://arxiv.org/abs/1504.00143}{arXiv:1504.00143}, 2015.

\bibitem[Bruch et~al.(2024)Bruch, Gai, and Ingber]{bruch2024fusion}
Bruch, S., Gai, S., and Ingber, A.
\newblock An analysis of fusion functions for hybrid retrieval.
\newblock \emph{ACM Transactions on Information Systems}, 42\penalty0
  (1):\penalty0 20:1--20:35, 2024.
\newblock \doi{10.1145/3596512}.

\bibitem[Cimpoi et~al.(2014)Cimpoi, Maji, Kokkinos, Mohamed, and
  Vedaldi]{Cimpoi_2014}
Cimpoi, M., Maji, S., Kokkinos, I., Mohamed, S., and Vedaldi, A.
\newblock Describing textures in the wild.
\newblock In \emph{2014 IEEE Conference on Computer Vision and Pattern
  Recognition}, pp.\  3606--3613. IEEE, June 2014.
\newblock \doi{10.1109/cvpr.2014.461}.

\bibitem[{cjadams} et~al.(2017){cjadams}, Sorensen, Elliott, Dixon, McDonald,
  {nithum}, and Cukierski]{jigsaw2017toxic}
{cjadams}, Sorensen, J., Elliott, J., Dixon, L., McDonald, M., {nithum}, and
  Cukierski, W.
\newblock Toxic comment classification challenge.
\newblock Kaggle competition,
  \url{https://kaggle.com/competitions/jigsaw-toxic-comment-classification-challenge},
  2017.

\bibitem[Cl{\'e}men{\c c}on \& Vayatis(2007)Cl{\'e}men{\c c}on and
  Vayatis]{clemencon2007ranking}
Cl{\'e}men{\c c}on, S. and Vayatis, N.
\newblock Ranking the best instances.
\newblock \emph{Journal of Machine Learning Research}, 8\penalty0
  (88):\penalty0 2671--2699, 2007.
\newblock URL \url{https://www.jmlr.org/papers/v8/clemencon07a.html}.

\bibitem[Ga{\^\i}ffas \& Lecu{\'e}(2011)Ga{\^\i}ffas and
  Lecu{\'e}]{gaiffas2011hyper}
Ga{\^\i}ffas, S. and Lecu{\'e}, G.
\newblock Hyper-sparse optimal aggregation.
\newblock \emph{Journal of Machine Learning Research}, 12\penalty0
  (50):\penalty0 1813--1833, 2011.
\newblock URL \url{https://www.jmlr.org/papers/v12/gaiffas11a.html}.

\bibitem[Goldberg \& Kercheval(2023)Goldberg and Kercheval]{goldberg2023james}
Goldberg, L.~R. and Kercheval, A.~N.
\newblock {J}ames--{S}tein for the leading eigenvector.
\newblock \emph{Proceedings of the National Academy of Sciences}, 120\penalty0
  (2):\penalty0 e2207046120, 2023.
\newblock \doi{10.1073/pnas.2207046120}.

\bibitem[Goswami et~al.(2026)Goswami, Magistri, van~de Ven, Twardowski,
  Bagdanov, Tuytelaars, and van~de Weijer]{goswami2026project}
Goswami, D., Magistri, S., van~de Ven, G.~M., Twardowski, B., Bagdanov, A.~D.,
  Tuytelaars, T., and van~de Weijer, J.
\newblock Project and mix: Task-semantic prototypes for few-shot image
  classification.
\newblock \href{https://arxiv.org/abs/2603.24528v2}{arXiv:2603.24528v2}, 2026.

\bibitem[Gurdogan \& Kercheval(2022)Gurdogan and
  Kercheval]{gurdogan2022multiple}
Gurdogan, H. and Kercheval, A.
\newblock Multiple anchor point shrinkage for the sample covariance matrix.
\newblock \emph{SIAM Journal on Financial Mathematics}, 13\penalty0
  (3):\penalty0 1112--1143, 2022.
\newblock \doi{10.1137/21M1446411}.

\bibitem[Hanneke \& Kpotufe(2019)Hanneke and Kpotufe]{hanneke2019value}
Hanneke, S. and Kpotufe, S.
\newblock On the value of target data in transfer learning.
\newblock In \emph{Advances in Neural Information Processing Systems 32}, 2019.

\bibitem[Helber et~al.(2019)Helber, Bischke, Dengel, and Borth]{Helber_2019}
Helber, P., Bischke, B., Dengel, A., and Borth, D.
\newblock {EuroSAT}: A novel dataset and deep learning benchmark for land use
  and land cover classification.
\newblock \emph{IEEE Journal of Selected Topics in Applied Earth Observations
  and Remote Sensing}, 12\penalty0 (7):\penalty0 2217--2226, July 2019.
\newblock ISSN 2151-1535.
\newblock \doi{10.1109/jstars.2019.2918242}.

\bibitem[Hernandez et~al.(2021)Hernandez, Kaplan, Henighan, and
  McCandlish]{hernandez2021scalinglawstransfer}
Hernandez, D., Kaplan, J., Henighan, T., and McCandlish, S.
\newblock Scaling laws for transfer.
\newblock arXiv:2102.01293, 2021.
\newblock URL \url{https://arxiv.org/abs/2102.01293}.

\bibitem[James \& Stein(1961)James and Stein]{james1961estimation}
James, W. and Stein, C.
\newblock Estimation with quadratic loss.
\newblock In \emph{Proceedings of the Fourth Berkeley Symposium on Mathematical
  Statistics and Probability}, volume~1, pp.\  361--379, Berkeley, 1961.
  University of California Press.

\bibitem[Jin et~al.(2024)Jin, Cao, Wang, He, Yuan, Li, Chen, Liu, and
  Zhao]{jin2024rwku}
Jin, Z., Cao, P., Wang, C., He, Z., Yuan, H., Li, J., Chen, Y., Liu, K., and
  Zhao, J.
\newblock {RWKU}: Benchmarking real-world knowledge unlearning for large
  language models.
\newblock In \emph{Advances in Neural Information Processing Systems 37,
  Datasets and Benchmarks Track}, pp.\  98213--98263, 2024.

\bibitem[Krizhevsky(2009)]{krizhevsky2009learning}
Krizhevsky, A.
\newblock Learning multiple layers of features from tiny images.
\newblock Technical report, University of Toronto, 2009.
\newblock URL
  \url{https://www.cs.toronto.edu/~kriz/learning-features-2009-TR.pdf}.

\bibitem[Ledoit \& Wolf(2004)Ledoit and Wolf]{ledoit2004well}
Ledoit, O. and Wolf, M.
\newblock A well-conditioned estimator for large-dimensional covariance
  matrices.
\newblock \emph{Journal of Multivariate Analysis}, 88\penalty0 (2):\penalty0
  365--411, 2004.

\bibitem[Li et~al.(2026)Li, Wang, Qian, Neumann, Xie, and Li]{li2026blending}
Li, L., Wang, B., Qian, Y., Neumann, T., Xie, X., and Li, G.
\newblock The blending ratio is not where the performance is: Diagnosing
  prototype blending for few-shot adaptation of vision-language models.
\newblock \href{https://arxiv.org/abs/2608.23634}{arXiv:2608.23634}, 2026.

\bibitem[Li et~al.(2022)Li, Cai, and Li]{li2022transfer}
Li, S., Cai, T.~T., and Li, H.
\newblock Transfer learning for high-dimensional linear regression: Prediction,
  estimation and minimax optimality.
\newblock \emph{Journal of the Royal Statistical Society Series B: Statistical
  Methodology}, 84\penalty0 (1):\penalty0 149--173, 2022.

\bibitem[Li et~al.(2025)Li, Wei, Zhao, Mao, Lu, Qiu, and He]{Li_2025}
Li, X., Wei, W., Zhao, K., Mao, J., Lu, Y., Qiu, S., and He, H.
\newblock Exploring {EEG} and eye movement fusion for multi-class target
  {RSVP-BCI}.
\newblock \emph{Information Fusion}, 121:\penalty0 103135, 2025.
\newblock \doi{10.1016/j.inffus.2025.103135}.

\bibitem[Lillis(2020)]{lillis2020evaluation}
Lillis, D.
\newblock On the evaluation of data fusion for information retrieval.
\newblock In \emph{Forum for Information Retrieval Evaluation}, pp.\  54--57.
  Association for Computing Machinery, 2020.
\newblock \doi{10.1145/3441501.3441506}.

\bibitem[Lindley(1962)]{lindley1962discussion}
Lindley, D.~V.
\newblock Discussion on {P}rofessor {S}tein's paper.
\newblock \emph{Journal of the Royal Statistical Society: Series B
  (Methodological)}, 24\penalty0 (2):\penalty0 285--287, 1962.
\newblock \doi{10.1111/j.2517-6161.1962.tb00459.x}.

\bibitem[Lindley \& Smith(1972)Lindley and Smith]{lindley1972bayes}
Lindley, D.~V. and Smith, A. F.~M.
\newblock Bayes estimates for the linear model.
\newblock \emph{Journal of the Royal Statistical Society: Series B
  (Methodological)}, 34\penalty0 (1):\penalty0 1--18, 1972.
\newblock \doi{10.1111/j.2517-6161.1972.tb00885.x}.

\bibitem[Mackey et~al.(2018)Mackey, Luo, and Eban]{mackey2018quantiles}
Mackey, A., Luo, X., and Eban, E.
\newblock Constrained classification and ranking via quantiles.
\newblock \href{https://arxiv.org/abs/1803.00067}{arXiv:1803.00067}, 2018.

\bibitem[Meisner et~al.(2021)Meisner, Carone, Pepe, and
  Kerr]{meisner2021combining}
Meisner, A., Carone, M., Pepe, M.~S., and Kerr, K.~F.
\newblock Combining biomarkers by maximizing the true positive rate for a fixed
  false positive rate.
\newblock \emph{Biometrical Journal}, 63\penalty0 (6):\penalty0 1223--1240,
  2021.
\newblock \doi{10.1002/bimj.202000210}.

\bibitem[Nilsback \& Zisserman(2008)Nilsback and Zisserman]{Nilsback_2008}
Nilsback, M.-E. and Zisserman, A.
\newblock Automated flower classification over a large number of classes.
\newblock In \emph{2008 Sixth Indian Conference on Computer Vision, Graphics \&
  Image Processing}, pp.\  722--729. IEEE, December 2008.
\newblock \doi{10.1109/icvgip.2008.47}.

\bibitem[Parkhi et~al.(2012)Parkhi, Vedaldi, Zisserman, and
  Jawahar]{Parkhi_2012}
Parkhi, O.~M., Vedaldi, A., Zisserman, A., and Jawahar, C.~V.
\newblock Cats and dogs.
\newblock In \emph{2012 IEEE Conference on Computer Vision and Pattern
  Recognition}, pp.\  3498--3505. IEEE, June 2012.
\newblock \doi{10.1109/cvpr.2012.6248092}.

\bibitem[{Qwen Team}(2026)]{qwen3.5}
{Qwen Team}.
\newblock {Qwen3.5}: Towards native multimodal agents, February 2026.
\newblock URL \url{https://qwen.ai/blog?id=qwen3.5}.

\bibitem[Radford et~al.(2021)Radford, Kim, Hallacy, Ramesh, Goh, Agarwal,
  Sastry, Askell, Mishkin, Clark, Krueger, and Sutskever]{pmlr-v139-radford21a}
Radford, A., Kim, J.~W., Hallacy, C., Ramesh, A., Goh, G., Agarwal, S., Sastry,
  G., Askell, A., Mishkin, P., Clark, J., Krueger, G., and Sutskever, I.
\newblock Learning transferable visual models from natural language
  supervision.
\newblock In Meila, M. and Zhang, T. (eds.), \emph{Proceedings of the 38th
  International Conference on Machine Learning}, volume 139 of
  \emph{Proceedings of Machine Learning Research}, pp.\  8748--8763. PMLR,
  18--24 Jul 2021.
\newblock URL \url{https://proceedings.mlr.press/v139/radford21a.html}.

\bibitem[Reeve et~al.(2021)Reeve, Cannings, and Samworth]{reeve2021adaptive}
Reeve, H. W.~J., Cannings, T.~I., and Samworth, R.~J.
\newblock Adaptive transfer learning.
\newblock \emph{The Annals of Statistics}, 49\penalty0 (6):\penalty0
  3618--3649, 2021.
\newblock \doi{10.1214/21-AOS2102}.

\bibitem[Reimers \& Gurevych(2019)Reimers and Gurevych]{reimers2019sentence}
Reimers, N. and Gurevych, I.
\newblock Sentence-{BERT}: Sentence embeddings using {S}iamese {BERT}-networks.
\newblock In \emph{Proceedings of EMNLP-IJCNLP 2019}, pp.\  3982--3992, 2019.

\bibitem[Rivet et~al.(2009)Rivet, Souloumiac, Attina, and Gibert]{Rivet_2009}
Rivet, B., Souloumiac, A., Attina, V., and Gibert, G.
\newblock {xDAWN} algorithm to enhance evoked potentials: Application to
  brain--computer interface.
\newblock \emph{IEEE Transactions on Biomedical Engineering}, 56\penalty0
  (8):\penalty0 2035--2043, 2009.
\newblock \doi{10.1109/TBME.2009.2012869}.

\bibitem[Robertson(1977)]{robertson1977probability}
Robertson, S.~E.
\newblock The probability ranking principle in {IR}.
\newblock \emph{Journal of Documentation}, 33\penalty0 (4):\penalty0 294--304,
  1977.
\newblock \doi{10.1108/eb026647}.

\bibitem[Rocchio(1971)]{rocchio1971relevance}
Rocchio, J.~J.
\newblock Relevance feedback in information retrieval.
\newblock In Salton, G. (ed.), \emph{The {SMART} Retrieval System: Experiments
  in Automatic Document Processing}, pp.\  313--323. Prentice-Hall, Englewood
  Cliffs, NJ, 1971.

\bibitem[Schler et~al.(2006)Schler, Koppel, Argamon, and
  Pennebaker]{schler2006effects}
Schler, J., Koppel, M., Argamon, S., and Pennebaker, J.~W.
\newblock Effects of age and gender on blogging.
\newblock In \emph{Computational Approaches to Analyzing Weblogs, Papers from
  the 2006 AAAI Spring Symposium (Technical Report SS-06-03)}, pp.\  199--205.
  AAAI, 2006.

\bibitem[Seong et~al.(2026)Seong, Hong, and Jung]{seong2026augmented}
Seong, G., Hong, S., and Jung, S.
\newblock Augmented {James--Stein} estimation for leading eigenvectors and
  eigenspaces in high dimensions.
\newblock \href{https://arxiv.org/abs/2609.34315}{arXiv:2609.34315}, 2026.

\bibitem[Song et~al.(2020)Song, Tan, Qin, Lu, and Liu]{song2020mpnet}
Song, K., Tan, X., Qin, T., Lu, J., and Liu, T.-Y.
\newblock {MPNet}: Masked and permuted pre-training for language understanding.
\newblock In \emph{Advances in Neural Information Processing Systems
  (NeurIPS)}, volume~33, pp.\  16857--16867, 2020.

\bibitem[Stein(1956)]{stein1956inadmissibility}
Stein, C.
\newblock Inadmissibility of the usual estimator for the mean of a multivariate
  normal distribution.
\newblock In \emph{Proceedings of the Third Berkeley Symposium on Mathematical
  Statistics and Probability}, volume~1, pp.\  197--206. University of
  California Press, 1956.

\bibitem[Tsybakov(2003)]{tsybakov2003optimal}
Tsybakov, A.~B.
\newblock Optimal rates of aggregation.
\newblock In \emph{Learning Theory and Kernel Machines (COLT/Kernel 2003)},
  volume 2777 of \emph{Lecture Notes in Computer Science}, pp.\  303--313.
  Springer, 2003.

\bibitem[Vogt \& Cottrell(1999)Vogt and Cottrell]{vogt1999fusion}
Vogt, C.~C. and Cottrell, G.~W.
\newblock Fusion via a linear combination of scores.
\newblock \emph{Information Retrieval}, 1:\penalty0 151--173, 1999.

\bibitem[Wang et~al.(2020)Wang, Wei, Dong, Bao, Yang, and Zhou]{wang2020minilm}
Wang, W., Wei, F., Dong, L., Bao, H., Yang, N., and Zhou, M.
\newblock {MiniLM}: Deep self-attention distillation for task-agnostic
  compression of pre-trained transformers.
\newblock In \emph{Advances in Neural Information Processing Systems 33}, pp.\
  5776--5788, 2020.

\bibitem[Wang et~al.(2013)Wang, Wang, Li, He, Chen, and Liu]{wang2013ndcg}
Wang, Y., Wang, L., Li, Y., He, D., Chen, W., and Liu, T.-Y.
\newblock A theoretical analysis of {NDCG} ranking measures.
\newblock In \emph{Proceedings of the 26th Annual Conference on Learning
  Theory}, volume~30 of \emph{Proceedings of Machine Learning Research}, pp.\
  25--54, 2013.
\newblock URL \url{https://proceedings.mlr.press/v30/Wang13.pdf}.

\bibitem[Weller et~al.(2024)Weller, Lo, Wadden, Lawrie, Van~Durme, Cohan, and
  Soldaini]{weller-etal-2024-generative}
Weller, O., Lo, K., Wadden, D., Lawrie, D., Van~Durme, B., Cohan, A., and
  Soldaini, L.
\newblock When do generative query and document expansions fail? a
  comprehensive study across methods, retrievers, and datasets.
\newblock In Graham, Y. and Purver, M. (eds.), \emph{Findings of the
  {A}ssociation for {C}omputational {L}inguistics: {EACL} 2024}, pp.\
  1987--2003, St. Julian{'}s, Malta, March 2024. Association for Computational
  Linguistics.
\newblock \doi{10.18653/v1/2024.findings-eacl.134}.
\newblock URL \url{https://aclanthology.org/2024.findings-eacl.134/}.

\bibitem[Zhang et~al.(2026)Zhang, Auddy, and Li]{zhang2026rda}
Zhang, H., Auddy, A., and Li, H.
\newblock Transfer learning via regularized random-effects linear discriminant
  analysis.
\newblock \emph{Journal of Machine Learning Research}, 27\penalty0
  (94):\penalty0 1--54, 2026.
\newblock URL \url{https://www.jmlr.org/papers/v27/25-0031.html}.

\end{thebibliography}
\end{document}